\documentclass[10pt,twocolumn,letterpaper]{article}

\usepackage[pagenumbers]{cvpr} %

\usepackage{xcolor}
\newcommand{\SO}{\mathrm{SO}}

\usepackage{amsmath}
\usepackage{gensymb}
\usepackage{cuted}
\usepackage{capt-of}

\usepackage{multirow}

\definecolor{cvprblue}{rgb}{0.21,0.49,0.74}
\usepackage[pagebackref,breaklinks,colorlinks,allcolors=cvprblue]{hyperref}
\hypersetup{
  pdftitle={Beyond Invariance: Learning Typed Multiview Representations},
  pdfauthor={Ashley Leung, Jerred Chen, Jacob Lin, Simon Weber, Ronald Clark}
}

\def\confName{CVPR}
\def\confYear{2027}

\title{Beyond Invariance: Learning Typed Multiview Representations}

\author{Ashley Leung
\qquad
Jerred Chen
\qquad
Jacob Lin
\qquad
Simon Weber
\qquad
Ronald Clark\\[1em]
Department of Computer Science, University of Oxford\\
}

\begin{document}
\maketitle

\begin{strip}
\vspace*{-15mm}
\centering
\includegraphics[width=\linewidth]%
{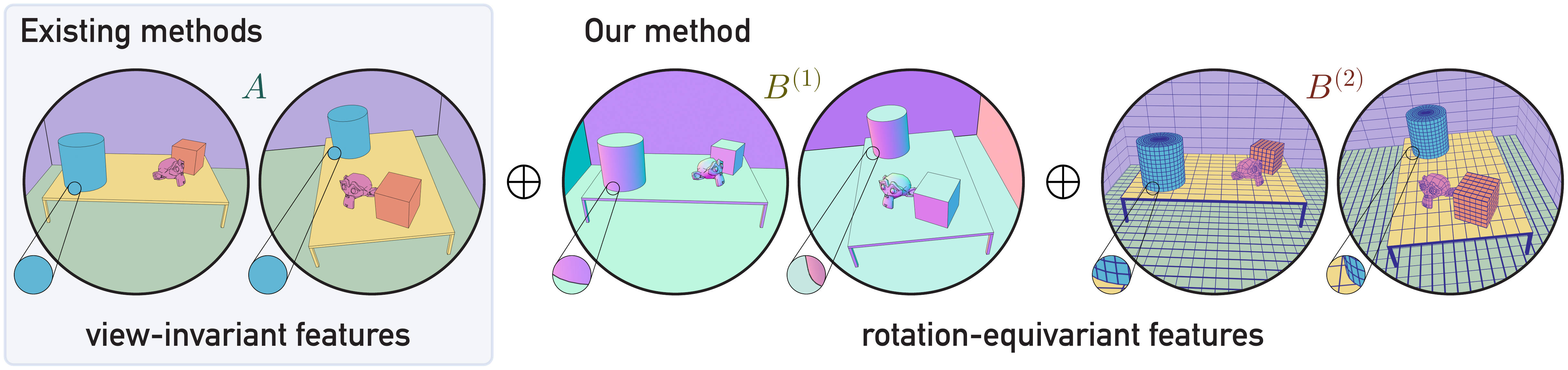}
\captionsetup{hypcap=false}
\captionof{figure}{\textbf{Our typed multiview features preserve both invariance and equivariance.} 
Existing multiview approaches \cite{segre2026multi,you2025multiview} encourage features to remain invariant across viewpoints, suppressing geometric information. In contrast, our framework explicitly separates view-invariant scalar features \((A)\) from rotation-equivariant vector \((B^{(1)})\) and tensor \((B^{(2)})\) features, whose transformation laws are described by Wigner $D$-matrices \cite{weiler20183d}. For a 3D point $p$ observed in views $i$ and $j$, let $R_{ji}$ denote the relative camera rotation. We enforce $A_j(p) \approx A_i(p)$ and $B_j^{(\ell)}(p) \approx D^{(\ell)}(R_{ji})B_i^{(\ell)}(p)$. This allows features to remain consistent across viewpoints while explicitly encoding how geometric information transforms under 3D rotations. We demonstrate the benefits of this representation across point correspondence, semantic segmentation, surface normal estimation, and principal curvature anisotropy prediction.
}
\captionsetup{hypcap=true}
\label{fig:teaser}%
\end{strip}

\begin{abstract}
Vision foundation models provide powerful representations for a wide range of visual tasks. Recent multiview approaches improve their cross-view consistency by enforcing feature invariance across viewpoints. However, this suppresses view-dependent geometric information. In this work, we propose typed multiview representations that explicitly separate invariant and equivariant features. Building on DINOv3, we learn scalar, vector, and tensor features that transform according to different representations of $\mathrm{SO}(3)$. Our training combines dense correspondence supervision for invariant features with Procrustes-based rotation supervision for equivariant features. We evaluate on point correspondence, semantic segmentation, surface normal prediction, and principal curvature anisotropy estimation. Experiments show that explicitly modelling geometric transformation properties improves 3D understanding while preserving multiview consistency. 
Project page: \href{https://leungashley.com/beyond-invariance}{\texttt{leungashley.com/beyond-invariance}}
\end{abstract}
\vspace{-3mm}
    
\section{Introduction}
\label{sec:intro}

Vision foundation models, such as DINO \cite{oquab2024dinov2,simeoni2025dinov3,caron2021emerging}, provide powerful general-purpose representations for a wide range of visual tasks. Although these models operate on 2D images, each image captures only a particular view of an underlying 3D scene. As foundation models are increasingly used for video understanding, object tracking, and world models \cite{zhou2025dinowm}, it is becoming important to understand how their representations relate across different observations of the same scene.

Previous work investigating the 3D awareness of foundation models \cite{el2024probing} identifies two desirable properties: encoding geometric information and maintaining consistency across viewpoints. Recent multiview approaches \cite{segre2026multi,you2025multiview} primarily address the latter by encouraging corresponding features to remain unchanged across views. This amounts to learning \emph{view-invariant} representations. Notably, although the term \emph{equivariance} is sometimes used in this context \cite{you2025multiview}, the enforced transformation law is more precisely described as invariance, a special case of equivariance.

\begin{figure}[h]
    \centering
    \includegraphics[width=\columnwidth]{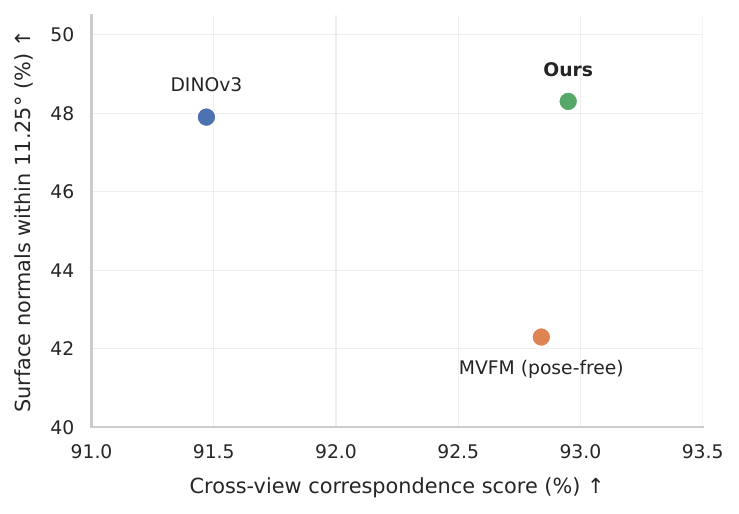}     
    \caption{\textbf{Improving correspondence while preserving geometry.}
    While pose-free MVFM \cite{segre2026multi} improves correspondence but reduces surface normal accuracy relative to DINOv3, our typed representations improve both.
    }

    \vspace{-4mm}
    \label{fig:improving}
\end{figure}

However, enforcing view-invariance alone can suppress important geometric information. Indeed, our experiments show that existing multiview approaches can improve point correspondence while degrading performance on geometry-sensitive tasks, such as surface normal prediction, compared to the original DINO representations (see \cref{fig:improving,fig:qual_normals}). Our key observation is that different visual properties naturally obey different transformation laws under changes in viewpoint. Semantic and intrinsic properties, such as object identity and albedo, are naturally view-invariant. In contrast, geometric quantities such as camera-space normals, orientations, and gravity directions transform predictably under 3D rotations. Rather than enforcing all features to remain unchanged, we argue that multiview representations should explicitly account for these distinct transformation properties. 

To this end, we introduce the concept of \emph{typed multiview representations}, in which features are decomposed into components according to how they transform under camera rotations. 
Building on the representation theory of $\SO(3)$, each feature type follows a prescribed transformation law described by a Wigner $D$-matrix \cite{weiler20183d}. In particular, invariant features correspond to the trivial representation, while equivariant features transform according to non-trivial representations. This provides a unified framework for learning both view-invariant and view-equivariant information (\cref{fig:teaser}).

We instantiate this idea through a feature lifting framework built on a shared, frozen DINOv3 backbone with three distinct LoRA \cite{hu2022lora} adapters, jointly trained to learn typed feature representations with different transformation properties. Our experiments show that our approach improves multiview consistency while preserving geometric understanding, requiring only a single RGB image at inference time. We evaluate our approach on point correspondence, cross-view segmentation, surface normal prediction, and principal curvature anisotropy estimation.

In summary, our work makes two core contributions. \textit{(i)} We revisit multiview representation learning through the lens of $\SO(3)$ representation theory, introducing typed features that distinguish invariance and equivariance through their transformation laws. \textit{(ii)} We propose a feature lifting framework that extends pretrained 2D foundation models beyond view-invariant representations, explicitly learning features that transform predictably under 3D rotations.
Our results demonstrate the effectiveness of this approach, achieving strong performance across both geometric understanding and multiview correspondence tasks (\cref{fig:improving}).

\section{Related work}
\label{sec:related_work}

Our work investigates learning multiview-consistent representations that preserve geometric information. It therefore relates to three research directions: vision foundation models for 3D understanding, multiview representation learning, and equivariant representation learning. 

\paragraph{Vision foundation models for 3D understanding.}
Self-supervised foundation models such as DINOv2 \cite{oquab2024dinov2} and DINOv3 \cite{simeoni2025dinov3} learn representations that encode geometric information without explicit 3D supervision. Probe3D \cite{el2024probing} shows that these features contain useful geometric information but exhibit limited cross-view consistency. SeeSE3 \cite{chen2026seese3} further identifies a latent Euclidean structure in DINOv3 \cite{simeoni2025dinov3}, enabling camera-motion recovery through a lightweight adapter. Together, these findings suggest that pretrained representations encode 3D geometry without necessarily transforming consistently across viewpoints. Other approaches learn geometry explicitly: DUSt3R \cite{wang2024dust3r} predicts 3D pointmaps, MASt3R \cite{leroy2024grounding} extends this framework to image matching, while VGGT \cite{wang2025vggt} and Depth Anything 3 \cite{lin2026depth} perform feed-forward 3D reconstruction from multiple views.

\paragraph{Learning consistent multiview representations.}
Recent methods improve cross-view consistency by aligning corresponding image features, addressing one aspect of 3D awareness identified by Probe3D \cite{el2024probing}. 3DCorrEnhance \cite{you2025multiview} encourages feature invariance using the Smooth-AP ranking loss \cite{brown2020smooth}. MVFM \cite{segre2026multi} introduces multiview adapters and learns correspondence localisation through a differentiable softargmax objective \cite{zhang2024telling}, while preserving pretrained feature similarities. Both approaches improve cross-view correspondence. Other methods incorporate geometric information through self-supervision or explicit priors. Poincar3 \cite{nordstrom2027poincar3} uses multiview self-distillation without geometric labels, whereas DINOcular \cite{almukhamedov2026dinocular} exploits depth-derived geometric priors. FiT3D \cite{yue2024improving} and SnD \cite{shavin2026splat} use 3D Gaussian representations to transfer geometric consistency to 2D features. Similarly, DDMS \cite{kwak2026ddms} distills knowledge from a multiview geometry model, while DUNE \cite{sariyildiz2025dune} combines 2D and 3D teachers. While these approaches improve multiview consistency and geometric awareness, they do not explicitly distinguish between invariant and rotation-equivariant features. In particular, as shown in \cref{fig:teaser}, enforcing feature invariance suppresses view-dependent geometric information, motivating representations that transform predictably under 3D rotations.

\paragraph{Equivariant representation learning.}
Equivariance describes how features transform under geometric transformations, with invariance corresponding to the trivial representation. Steerable CNNs \cite{cohen2017steerable}, Tensor Field Networks \cite{thomas2018tensor}, and 3D Steerable CNNs \cite{weiler20183d} enforce equivariance architecturally through prescribed transformation laws for scalar, vector, and tensor features. However, arbitrary 3D viewpoint changes do not induce fixed transformations of 2D images due to projection and occlusion, making equivariance challenging to learn directly in image representations. Equivariant Neural Rendering \cite{dupont2020equivariant} learns 3D-transformable scene representations from images, while Image to Sphere \cite{klee2023image} projects image features onto the sphere for $\SO(3)$-equivariant processing. Equivariant Contrastive Learning \cite{dangovski2022equivariant} combines invariance and equivariance in self-supervised learning, and Lee et al. \cite{lee2023learning} derive invariant descriptors from rotation-equivariant features. 
Our work instead learns typed features directly from a pretrained visual foundation model, in which features are organised according to their transformation properties under 3D rotations.

\section{Typed multiview representations}
\label{sec:typed_representations}

We first establish the mathematical foundations and our problem formulation (\cref{subsec:background}), then describe our feature architecture (\cref{subsec:typed_features}).

\subsection{SO(3) representations and equivariant features}
\label{subsec:background}

Let $\SO(3)$ denote the group of 3D rotations, and $\mathrm{GL}(V)$ the group of invertible linear transformations of a vector space $V$. A \emph{representation} $\rho:\SO(3)\to\mathrm{GL}(V)$ associates each rotation $R$ with a linear transformation $\rho(R)$, such that $\rho(R_1R_2)=\rho(R_1)\rho(R_2)$ for all $R_1,R_2\in\SO(3)$. Representations provide a mathematical framework for describing how features transform under rotations.

\paragraph{Irreducible representations.}
As pointed out in~\cite{weiler20183d}, any finite-dimensional representation of $\SO(3)$ can be decomposed into simpler building blocks, known as \emph{irreducible representations} (irreps). An irrep cannot be further decomposed into smaller subspaces preserved by all rotations. The real irreps of $\SO(3)$ are indexed by integer degrees $\ell\geq 0$, each acting on a $(2\ell+1)$-dimensional vector space $V_\ell$.

These transformations are described by the real Wigner $D$-matrices $D^{(\ell)}(R)\in \mathbb{R}^{(2\ell+1)\times(2\ell+1)}$.
Given a choice of basis, a feature $f^{(\ell)}\in V_\ell$ transforms under a rotation $R$ as
\begin{equation}
    f^{(\ell)}
    \mapsto D^{(\ell)}(R)f^{(\ell)}.
    \label{eq:irrep_transformation}
\end{equation}
The lowest degrees have intuitive geometric interpretations: $\ell=0$ corresponds to rotation-invariant scalars, $\ell=1$ to 3D vectors, and $\ell=2$ to five-dimensional features equivalent to symmetric, traceless $3\times3$ tensors. In a suitable Cartesian representation, the latter two transform as $v\mapsto Rv$ and $Q\mapsto RQR^\top$, where $v\in\mathbb{R}^3$ and $Q\in\mathbb{R}^{3\times3}$ is symmetric and traceless.

\paragraph{Typed feature spaces.}
A general feature space can combine multiple irreps, including several independent copies of the same degree.
We write
\begin{equation}
    V=\bigoplus_{\ell=0}^{L}m_\ell V_\ell,
    \label{eq:irrep_decomposition}
\end{equation}
where $\bigoplus$ denotes the direct sum and $m_\ell$ the number of copies of $V_\ell$. Each copy contains $2\ell+1$ channels: for example, a degree-one copy represents a 3D vector (3 channels), while a degree-two copy represents a symmetric traceless tensor (5 channels).

Each copy transforms independently under its corresponding Wigner $D$-matrix, yielding
\begin{equation}
    \rho(R)= \bigoplus_{\ell=0}^{L} \bigoplus_{k=1}^{m_\ell} D^{(\ell)}(R).
    \label{eq:typed_rotation}
\end{equation}
Existing multiview feature learning approaches \cite{segre2026multi,you2025multiview} primarily enforce invariance, corresponding to the trivial representation $\rho(R)=I$ for all $R\in\SO(3)$. In contrast, our framework also considers non-trivial representations, allowing features to transform predictably under 3D rotations.

\paragraph{Problem formulation.}
Consider a 3D point $p$ observed in two views $i$ and $j$, with camera-to-world rotations $R_i$ and $R_j$. The relative rotation $R_{ji}=R_j^\top R_i$ maps vectors from camera frame $i$ to frame $j$. For the same point $p$, the corresponding features should therefore transform consistently with this rotation.

Let $f_{i,k}^{(\ell)}(p)\in V_\ell$ denote the $k$-th feature copy of degree $\ell$ extracted at the projection of $p$ in view $i$. 
We seek
\begin{equation}
    f_{j,k}^{(\ell)}(p) \approx D^{(\ell)}(R_{ji})f_{i,k}^{(\ell)}(p),
    \label{eq:multiview_equivariance}
\end{equation}
for each degree $\ell$ and copy $k=1,\ldots,m_\ell$. For $\ell=0$, this reduces to conventional multiview invariance, whereas higher-degree features transform according to the relative camera rotation.

\subsection{Typed feature architecture}
\label{subsec:typed_features}

To this end, our framework builds on a pretrained visual foundation model, adapted through lightweight finetuning. Given an RGB image $I_i$, we obtain a dense representation consisting of three typed components:
\begin{equation}
    F_i=A_i\oplus B_i^{(1)}\oplus B_i^{(2)},
    \label{eq:typed_features}
\end{equation}
where $A_i$ contains $m_0$ invariant scalar channels, $B_i^{(1)}$ contains $m_1$ three-dimensional vectors, and $B_i^{(2)}$ contains $m_2$ five-dimensional tensor copies. The total feature dimension is therefore $d=m_0+3m_1+5m_2$.

These components correspond to the degrees $\ell=0,1,2$ introduced in \cref{subsec:background}. For corresponding observations of a 3D point $p$, we seek invariant features satisfying $A_j(p)\approx A_i(p)$, while each equivariant feature $B_{i,k}^{(\ell)}(p)$, $\ell\in\{1,2\}$, is trained to satisfy the transformation law in \cref{eq:multiview_equivariance}.

\begin{figure*}[t]
    \centering
    \includegraphics[width=\textwidth]{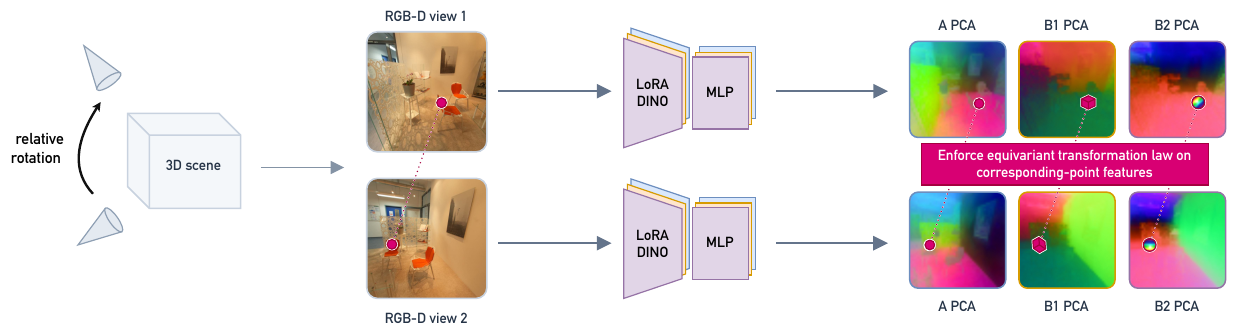}
    \caption{\textbf{Overview of our multiview training setup.}
Given two RGB-D views with known camera poses, we extract dense features using a shared frozen DINOv3 backbone with three separate LoRA adapters and MLP projectors, producing invariant scalar features ($A$) and equivariant vector ($B^{(1)}$) and tensor ($B^{(2)}$) features, visualised using PCA. Depth and camera poses provide 3D correspondences and relative rotations to supervise invariance for $A$ and the prescribed $\SO(3)$ transformation laws for $B^{(1)}$ and $B^{(2)}$.
At inference time, each view is processed independently from a single RGB image; we do not require camera pose or depth.
    }
    \label{fig:architecture}
\end{figure*}

In our experiments, we instantiate this framework using a LoRA-adapted DINOv3 backbone (see \cref{fig:architecture}), and demonstrate its applicability to other foundation models in App.~\ref{app:other_backbones}. The desired transformation properties are learned through the objectives described in the following section.

\section{Learning typed representations}
\label{sec:learning}

We first describe the invariance and equivariance objectives (\cref{subsec:invariance_loss,subsec:equivariance_loss}). Then, we detail the geometric feature regularisation (\cref{subsec:geometry_regularisation}).

\subsection{Invariance loss}
\label{subsec:invariance_loss}

We supervise invariant features $A$ using a geometry-aware dense correspondence objective, following Zhang et al. \cite{zhang2024telling} and MVFM \cite{segre2026multi}, together with a relational similarity regulariser that preserves the structure of pretrained DINOv3 features.

\paragraph{Dense correspondence supervision.}
Given $N$ spatial correspondences $\{(p_i^n,p_j^n)\}_{n=1}^N$ between views $i$ and $j$, let $\bar A_i(p_i^n)$ denote the $\ell_2$-normalised source feature sampled bilinearly at $p_i^n$, and $\bar A_j(q)$ the normalised target feature at grid location $q\in\Omega_j$.

For each correspondence, we compute cosine similarities and apply a spatial softmax:
\begin{equation}
\begin{aligned}
    s_n(q)&=\bar A_i(p_i^n)^\top\bar A_j(q),\\
    \pi_n(q)&=
    \frac{\exp(s_n(q)/\beta)}
    {\sum_{q'\in\Omega_j}\exp(s_n(q')/\beta)},
\end{aligned}
\label{eq:correspondence_softmax}
\end{equation}
where $\beta$ is the softmax temperature.

The predicted target location is the expectation
\begin{equation}
    \hat x_j^n=\sum_{q\in\Omega_j}\pi_n(q)x(q),
    \label{eq:correspondence_softargmax}
\end{equation}
where $x(q)\in[-1,1]^2$ denotes the normalised feature-grid coordinates. Given the ground-truth target location $x_j^n$ in the same coordinate system, we minimise the coordinate-wise Huber loss
\begin{equation}
    \mathcal L_{\mathrm{corr}}
    =
    \frac{1}{2N}
    \sum_{n=1}^{N}\sum_{d\in\{x,y\}}
    h_\delta(\hat x_{j,d}^n-x_{j,d}^n),
    \label{eq:invariance_corr}
\end{equation}
where $h_\delta$ denotes the Huber loss with threshold $\delta$. This encourages corresponding points to have discriminative features relative to other target locations, without directly regressing feature vectors across views.

\paragraph{Semantic regularisation.}
Unlike MVFM \cite{segre2026multi}, which directly matches pretrained descriptors, we preserve pretrained semantic relationships by regularising pairwise feature similarities. We use a separate frozen DINOv3 encoder to extract final-layer reference features $T_v$ at the same $N$ correspondence locations in each view $v\in\{i,j\}$.

Let $\bar A_v^n$ and $\bar T_v^n$ denote the normalised student and reference descriptors. For a given view $v$, their similarity matrices are
\begin{equation}
\begin{gathered}
    S_{nm}^{A}=\langle\bar A_v^n,\bar A_v^m\rangle,
    \quad
    S_{nm}^{T}=\langle\bar T_v^n,\bar T_v^m\rangle \,,
\end{gathered}
\end{equation}
and we minimise the squared difference:
\begin{equation}
    \mathcal L_{\mathrm{sim}}(A_v,T_v)
    =
    \frac{1}{N(N-1)}
    \sum_{n\neq m}
    (S_{nm}^{A}-S_{nm}^{T})^2.
    \label{eq:similarity_regulariser}
\end{equation}

The complete invariance objective is
\begin{equation}
\begin{aligned}
    \mathcal L_A
    =\mathcal L_{\mathrm{corr}}
    +\frac{\lambda_{\mathrm{sim}}}{2}
    \big[
        \mathcal L_{\mathrm{sim}}(A_i,T_i)
        +\mathcal L_{\mathrm{sim}}(A_j,T_j)
    \big],
\end{aligned}
\label{eq:invariance_total}
\end{equation}
where $\lambda_{\mathrm{sim}}$ controls the regularisation strength.

\subsection{Procrustes-based equivariance supervision}
\label{subsec:equivariance_loss}

We supervise the equivariant features $B^{(1)}$ and $B^{(2)}$ through two complementary objectives: rotation recovery, which encourages geometrically informative features, and direct feature alignment, which enforces equivariance at individual correspondences.

Given $N$ correspondences between views $i$ and $j$, let $b_{v,n,k}^{(\ell)} \in \mathbb{R}^{2\ell+1}$ denote the feature of degree $\ell$ at correspondence $n$ in view $v\in\{i,j\}$, where $k=1,\ldots,m_\ell$ indexes the copies of this representation. We bilinearly sample the dense feature maps and independently $\ell_2$-normalise each irrep copy, denoted by $\bar b_{v,n,k}^{(\ell)}$.

\paragraph{Vector $B^{(1)}$ features.}
We estimate a single relative rotation from all corresponding degree-one vectors by solving the 
Procrustes problem \cite{gower2004procrustes}:
\begin{equation}
    \hat R_{ji}^{(1)}
    =
    \underset{R\in\SO(3)}{\arg\min}
    \sum_{n=1}^{N}\sum_{k=1}^{m_1}
    \left\|
        \bar b_{j,n,k}^{(1)}
        -R\bar b_{i,n,k}^{(1)}
    \right\|_2^2 \,,
    \label{eq:b1_procrustes}
\end{equation}
with the Kabsch algorithm \cite{kabsch1976solution}. From the singular value decomposition of the cross-covariance matrix,
\begin{equation}
    C^{(1)}
    =
    \sum_{n,k}
    \bar b_{j,n,k}^{(1)}
    \bar b_{i,n,k}^{(1)\top}
    =U\Sigma V^\top,
\end{equation}
we obtain the estimated rotation
\begin{equation}
    \hat R_{ji}^{(1)}
    =
    U\operatorname{diag}
    (1,1,\det(UV^\top))V^\top.
    \label{eq:kabsch_solution}
\end{equation}
The determinant correction excludes reflections, restricting the solution to $\SO(3)$.

\paragraph{Tensor $B^{(2)}$ features.}
Degree-two features transform under the five-dimensional representation $D^{(2)}(R)$. However, estimating an arbitrary orthogonal transformation in $\mathbb R^5$ does not guarantee that it corresponds to a 3D rotation \cite{geiger2022e3nn}. We therefore estimate the underlying 3D rotation $R\in\SO(3)$ directly. To estimate a single rotation from all corresponding tensor features, we compute their pooled cross-covariance:
\begin{equation}
    C^{(2)}
    =
    \frac{1}{Nm_2}
    \sum_{n=1}^{N}\sum_{k=1}^{m_2}
    \bar b_{j,n,k}^{(2)}
    \bar b_{i,n,k}^{(2)\top}.
    \label{eq:b2_covariance}
\end{equation}
We then maximise feature agreement over $\SO(3)$:
\begin{equation}
    \hat R_{ji}^{(2)}
    =
    \underset{R\in\SO(3)}{\arg\max}
    \operatorname{tr}\left(
        C^{(2)\top}D^{(2)}(R)
    \right).
    \label{eq:b2_pooled_objective}
\end{equation}
We approximately solve this problem by evaluating a fixed grid of candidate rotations and refining the best candidate using Newton-style updates on $\SO(3)$. 
The construction of $D^{(2)}(R)$, the numerical solver, and its differentiation are detailed in App.~\ref{app:implementation}.

\paragraph{Supervising relative rotation recovery.}
To encourage equivariant features to encode the relative camera rotation, we supervise the rotation recovered from the features of each degree $\ell\in\{1,2\}$ using
\begin{equation}
    \mathcal L_{\ell,\mathrm{rot}}
    =
    1-\frac{
        \operatorname{tr}(R_{ji}^\top\hat R_{ji}^{(\ell)})-1
    }{2},
    \label{eq:rotation_recovery_loss}
\end{equation}
which equals $1-\cos\theta$, where $\theta$ is the angular error between the estimated and ground-truth rotations.

\paragraph{Direct feature alignment.}
While rotation recovery encourages the features to encode the correct relative rotation, it does not guarantee equivariance at individual correspondences, as errors can cancel out when pooling features. We therefore additionally enforce the transformation law in \cref{eq:multiview_equivariance} using the ground-truth rotation:
\begin{equation}
    \mathcal L_{\ell,\mathrm{res}}
    =
    \frac{1}{Nm_\ell}
    \sum_{n=1}^{N}\sum_{k=1}^{m_\ell}
    \left\|
        \bar b_{j,n,k}^{(\ell)}
        -D^{(\ell)}(R_{ji})
        \bar b_{i,n,k}^{(\ell)}
    \right\|_2^2.
    \label{eq:equivariance_residual}
\end{equation}
Here $D^{(1)}(R)=R$, and 
$D^{(2)}(R)$ is computed using  the fixed real irrep basis implemented in e3nn \cite{geiger2022e3nn}.

The combined equivariance objective for degree $\ell$ is
\begin{equation}
    \mathcal L_{B^{(\ell)}}^{\mathrm{eq}}
    =
    \mathcal L_{\ell,\mathrm{rot}}
    +\lambda_{\mathrm{res}}\mathcal L_{\ell,\mathrm{res}}.
    \label{eq:equivariance_total}
\end{equation}

\subsection{Geometric feature regularisation}
\label{subsec:geometry_regularisation}

Equivariance supervision alone does not prevent redundant or spatially degenerate features. We therefore introduce four complementary regularisers: \emph{inter-copy decorrelation} $\mathcal R_{\mathrm{decorr}}^{(\ell)}$ discourages redundant feature copies; \emph{spatial directional isotropy} $\mathcal R_{\mathrm{spcov}}^{(\ell)}$ encourages each copy to represent diverse directions across the image; \emph{zero-mean regularisation} $\mathcal R_{\mathrm{mean}}^{(\ell)}$ suppresses persistent directional biases; and \emph{edge-aware smoothness} $\mathcal R_{\mathrm{smooth}}^{(\ell)}$ promotes spatial coherence while preserving image boundaries. All four regularisers are compatible with the prescribed rotation transformations. Their mathematical definitions are provided in App.~\ref{app:geometry_regularisation}.

The complete objective for each geometric branch is
\begin{equation}
\begin{aligned}
    \mathcal L_{B^{(\ell)}}
    ={}&
    \mathcal L_{B^{(\ell)}}^{\mathrm{eq}}
    +\lambda_{\mathrm{decorr}}\mathcal R_{\mathrm{decorr}}^{(\ell)}
    +\lambda_{\mathrm{spcov}}\mathcal R_{\mathrm{spcov}}^{(\ell)}\\
    &+\lambda_{\mathrm{mean}}\mathcal R_{\mathrm{mean}}^{(\ell)}
    +\lambda_{\mathrm{smooth}}\mathcal R_{\mathrm{smooth}}^{(\ell)}.
\end{aligned}
\label{eq:geometry_total}
\end{equation}

\paragraph{Overall training objective.}
We jointly optimise the invariant and equivariant branches using
\begin{equation}
    \mathcal L
    =
    \lambda_0\mathcal L_A
    +\lambda_1\mathcal L_{B^{(1)}}
    +\lambda_2\mathcal L_{B^{(2)}}.
    \label{eq:overall_loss}
\end{equation}
The training details are provided in the following section.

\section{Experiments}
\label{sec:experiments}

We evaluate our typed multiview representation on four downstream tasks: cross-view point correspondence (\cref{sec:cross_view_point_correspondence}), semantic segmentation (\cref{sec:cross_view_semantic_segmentation}), surface normal estimation (\cref{sec:surface_normal_estimation}), and principal curvature anisotropy prediction (\cref{sec:principal_curvature}). Together, these tasks assess whether our representation \textit{(i)} learns consistent view-invariant features, \textit{(ii)} preserves geometric information relevant to 3D understanding, and \textit{(iii)} benefits from explicitly separating invariant and rotation-equivariant feature components.

\paragraph{Dataset and correspondences.}
We train on ScanNet++ \cite{yeshwanth2023scannet++} using calibrated DSLR images, camera poses and depth maps, with 219 training and 10 validation scenes. For each image pair, we construct correspondences by backprojecting source depth pixels into 3D and reprojecting them into the target view. We retain points within both image boundaries that satisfy target-view depth consistency, requiring a depth discrepancy below $0.05\max(z,1)$ metres, where $z$ is the observed target depth in metres. We sample $N=128$ correspondences per accepted pair.

To increase rotational diversity, we apply random multiples of $90^\circ$ in-plane rotation to each image, updating camera intrinsics and extrinsics consistently. Images are resized with aspect ratio preserved and centre-cropped to $512\times512$ pixels, yielding $32\times32$ dense feature maps.

\paragraph{Baselines.}
We compare against the pretrained DINOv3 backbone \cite{simeoni2025dinov3} and MVFM (pose-free and DINOv3 variants) \cite{segre2026multi}. Unless otherwise stated, we evaluate frozen representations without further backbone adaptation, using the invariant features $A$ for correspondence and semantic tasks, and augmenting multi-layer backbone features (either pretrained DINOv3 or our LoRA-adapted invariant stream, denoted LoRA DINOv3) with our equivariant features $B^{(1)}$ and $B^{(2)}$ for geometric tasks.

\paragraph{Implementation details.}
We use a frozen DINOv3 backbone with three separate LoRA adapters (rank 16) and projectors producing $m_0=m_1=m_2=384$ feature copies. We train on ScanNet++ \cite{yeshwanth2023scannet++} for 12 epochs using AdamW, with batch size 16 image pairs and initial learning rate $3\times10^{-4}$. The remaining hyperparameters, loss weights, and rotation solver settings are provided in App.~\ref{app:implementation}.

\begin{table}[t]
    \centering
    \footnotesize
    \setlength{\tabcolsep}{4.5pt}
    \begin{tabular}{@{}lcccc@{}}
        \toprule
        \multirow{2}{*}{Base model}
        & \multicolumn{2}{c}{NAVI Multiview $\downarrow$}
        & \multicolumn{2}{c}{NAVI Wild $\downarrow$} \\
        \cmidrule(lr){2-3} \cmidrule(lr){4-5}
        & All & ${\ge}30^\circ$ & All & ${\ge}30^\circ$ \\
        \midrule

        Ours (MVT: $A$)
        & \textbf{0.0705} & \textbf{0.0802} & \textbf{0.0979} & \textbf{0.1081} \\

        MVFM (pose-free)
        & 0.0716 & 0.0825 & 0.1244 & 0.1380 \\

        MVFM-DINOv3 (posed)
        & 0.0867 & 0.1003 & 0.1086 & 0.1226 \\

        DINOv3
        & 0.0853 & 0.0984 & 0.1108 & 0.1248 \\

        \bottomrule
    \end{tabular}
    \caption{\textbf{Cross-view point correspondence on NAVI.}
    Our invariant features achieve the lowest correspondence errors across both Multiview and Wild splits, including wide-baseline pairs ($\Delta\theta\geq30^\circ$). We report mean location error normalised by the longer target-image dimension ($\downarrow$).}
    \label{tab:correspondence_results}
\end{table}

\subsection{Cross-view point correspondence}
\label{sec:cross_view_point_correspondence}

We evaluate whether our invariant features $A$ improve the ability to identify corresponding physical points across views. Unlike semantic correspondence, this task requires distinguishing individual 3D points, including those with similar appearance.

We evaluate on NAVI \cite{jampani2023navi}, constructing ground-truth correspondences by projecting 3D surface points onto calibrated image pairs across the Multiview ($1{,}025$ visible correspondences; $853$ with $\Delta\theta \ge 30^\circ$) and Wild ($992$ correspondences; $848$ with $\Delta\theta \ge 30^\circ$) splits. 
Following \cite{segre2026multi,you2025multiview}, we perform nearest-neighbour matching using cosine similarity: for each source query, we retrieve the most similar descriptor over all target-image pixels. 
We measure the normalised location error.

We compare our invariant $A$ features against DINOv3 and MVFM under the same evaluation protocol. As shown in \cref{tab:correspondence_results}, our invariant features achieve the lowest location error across all splits, reducing error relative to DINOv3 from $0.0853$ to $0.0705$ on Multiview and from $0.1108$ to $0.0979$ on Wild, while also outperforming the 4-view MVFM baselines ($0.0716$ on Multiview and $0.1086$ on Wild), with consistent gains on wide-baseline pairs ($\Delta\theta \ge 30^\circ$).

These results indicate that explicitly learning an invariant feature subspace improves cross-view correspondence consistency relative to both the pretrained backbone and existing multiview adaptation methods, while operating on a single unposed image per view.

\begin{table}[t]
    \centering
    \footnotesize
    \begin{tabular}{lcccc}
        \toprule
        Base model
        & \multicolumn{2}{c}{NYUv2}
        & \multicolumn{2}{c}{NAVI} \\
        \cmidrule(lr){2-3}
        \cmidrule(lr){4-5}
        & Foreground & All-40 & Multiview & Wild \\
        \textit{(\# queries)}
        & (2,860) & (4,968) & (560) & (544) \\
        \midrule
        Ours (MVT: $A$)
        & \textbf{0.604}
        & \textbf{0.592}
        & \textbf{0.895}
        & \textbf{0.907} \\

        MVFM (DINOv3)
        & 0.547 & 0.540 & 0.861 & 0.878 \\

        MVFM (pose-free)
        & 0.524 & 0.522 & 0.722 & 0.752 \\

        DINOv3
        & 0.582 & 0.575 & 0.883 & 0.893 \\
        \bottomrule
    \end{tabular}
    \caption{\textbf{Cross-view semantic segmentation.} Our invariant features achieve the highest average precision across NYUv2 and NAVI, demonstrating that improved multiview consistency preserves semantic information. Cross-view segmentation is performed directly through feature similarity, without a task-specific segmentation head. Higher is better.}
    \label{tab:crossview_segmentation}
\end{table}

\subsection{Cross-view semantic segmentation}
\label{sec:cross_view_semantic_segmentation}

We next evaluate whether learning view-consistent features preserves the semantic information of the pretrained representation. Following the training-free protocol of \cite{segre2026multi}, we assess whether our invariant features $A$ can identify semantically related regions across views without a learned segmentation head.

Given a query point $p$ in a reference view, we compute the cosine similarity between its feature $A(p)$ and all spatial features in the other views. These similarities can be thresholded to define a binary segmentation of the queried semantic region. On NYUv2 \cite{silberman2012indoornyuv2}, we evaluate retrieval of the same semantic class across views, considering either foreground-object classes or all 40 NYU classes. On NAVI \cite{jampani2023navi}, we evaluate object foreground retrieval against background in the Multiview and Wild test splits. We report average precision (AP), averaged over queries, and compare against DINOv3 and MVFM (both pose-conditioned and pose-free variants).

As shown in \cref{tab:crossview_segmentation}, our invariant features achieve the highest AP across all four settings. Compared with DINOv3, AP improves from 0.582 to 0.604 on NYUv2 Foreground Objects and from 0.575 to 0.592 on All-40. On NAVI, AP improves from 0.883 to 0.895 on Multiview and from 0.893 to 0.907 on Wild. These results suggest that improving cross-view consistency need not compromise pretrained semantic information; our invariant features instead improve the ability to identify semantically related regions across views.

\begin{table*}[t]
    \centering
    \footnotesize
    \begin{tabular}{lccccccc}
        \toprule
        \multirow{2}{*}{\shortstack[l]{Base model}}
        & \multicolumn{2}{c}{Angular error ($^\circ$) $\downarrow$}
        & \multicolumn{3}{c}{\% within $\uparrow$}
        & \multirow{2}{*}{\shortstack{Multiview\\3D consistency ($^\circ$) $\downarrow$}}  &\multirow{2}{*}{\shortstack{$180^\circ$ roll error ($^\circ$) $\downarrow$}}\\
        \cmidrule(lr){2-3}
        \cmidrule(lr){4-6}
        & Mean & Median
        & $11.25^\circ$ & $22.5^\circ$ & $30^\circ$
        &  &\\
        \midrule

        Ours (DINOv3 $+B^{(1)}+B^{(2)}$)
        & \textbf{16.44}
        & \textbf{11.69}
        & \textbf{48.3}
        & \textbf{77.1}
        & \textbf{86.1}
        & \textbf{17.93}
        & \textbf{30.32}\\

        Ours (LoRA DINOv3 $+B^{(1)}+B^{(2)}$)
        & 16.70
        & 11.96
        & 47.2
        & 76.4
        & 85.7
        & 18.45  &31.10\\

        MVFM (4-view pose-free)
        & 18.07
        & 13.31
        & 42.3
        & 73.2
        & 83.4
        & 20.12  &35.12\\

        DINOv3
        & 16.54
        & 11.79
        & 47.9
        & 76.9
        & 85.9
        & 18.73  &30.69\\

        \bottomrule
    \end{tabular}
    \caption{\textbf{Surface normal estimation on NAVI.} Augmenting frozen DINOv3 with our typed features improves normal accuracy and cross-view consistency over DINOv3 and MVFM, despite processing each image independently. All methods use frozen features with a trained DPT probe; MVFM processes four views jointly.}
    \label{tab:normal_results}
    \vspace{-2mm}
\end{table*}

\begin{figure}[t]
    \centering
    \footnotesize
    \setlength{\tabcolsep}{1.0pt}
    \renewcommand{\arraystretch}{0.75}
    \begin{tabular}{ccccc}
        {\scriptsize Input} & {\scriptsize GT} & {\scriptsize DINOv3} & {\scriptsize MVFM} & {\scriptsize Ours} \\[2pt]
        \includegraphics[width=0.188\columnwidth]{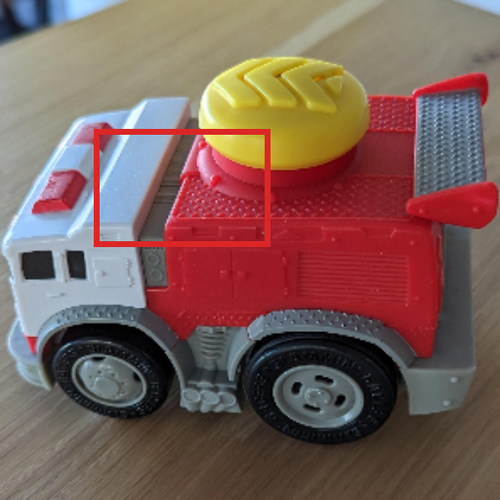} &
        \includegraphics[width=0.188\columnwidth]{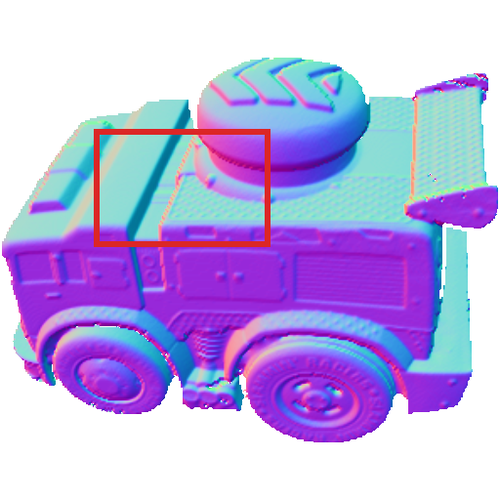} &
        \includegraphics[width=0.188\columnwidth]{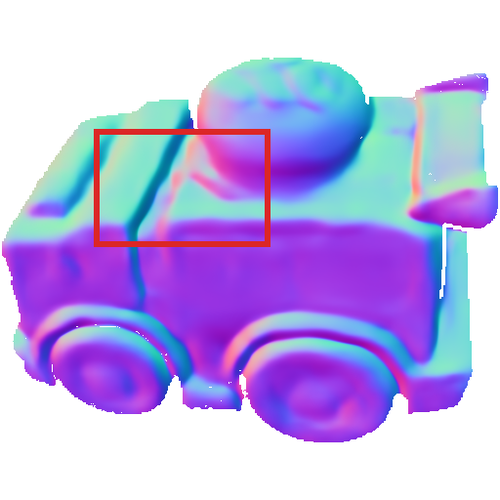} &
        \includegraphics[width=0.188\columnwidth]{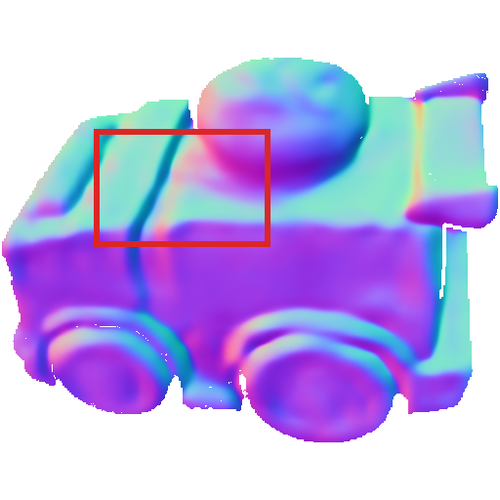} &
        \includegraphics[width=0.188\columnwidth]{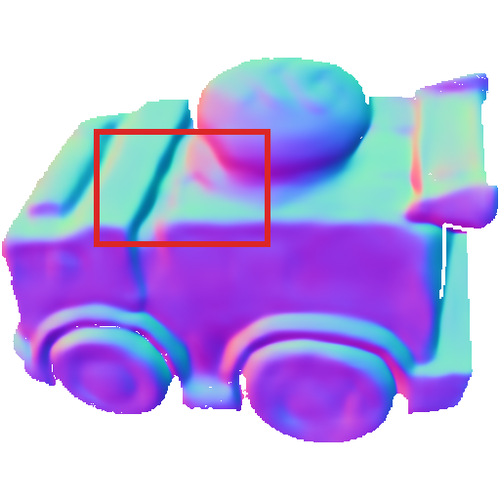} \\[1pt]
        \includegraphics[width=0.188\columnwidth]{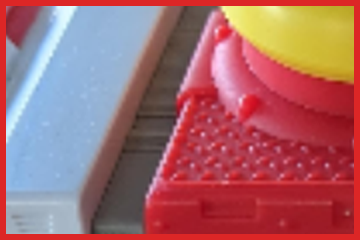} &
        \includegraphics[width=0.188\columnwidth]{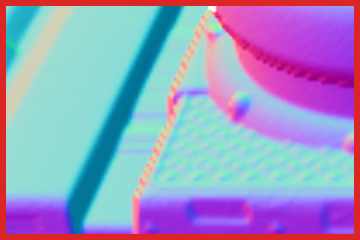} &
        \includegraphics[width=0.188\columnwidth]{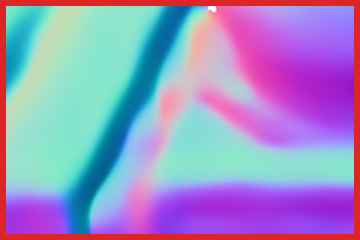} &
        \includegraphics[width=0.188\columnwidth]{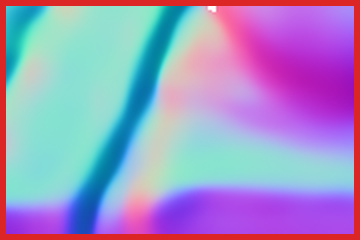} &
        \includegraphics[width=0.188\columnwidth]{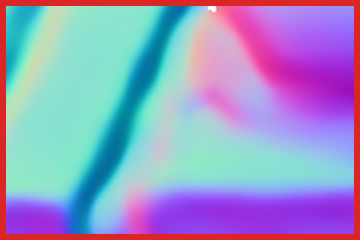} \\[4pt]
        \includegraphics[width=0.188\columnwidth]{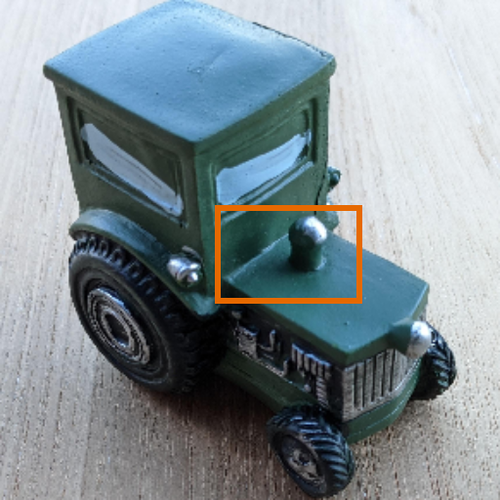} &
        \includegraphics[width=0.188\columnwidth]{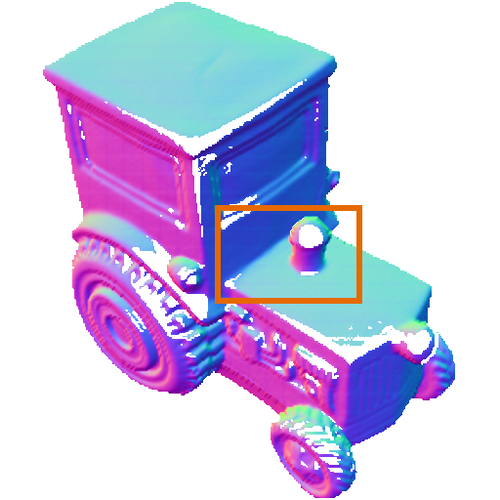} &
        \includegraphics[width=0.188\columnwidth]{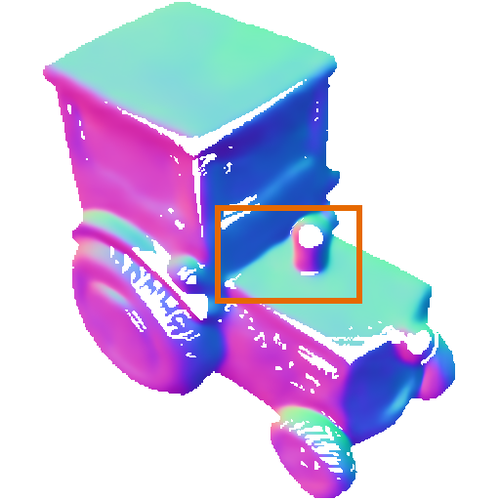} &
        \includegraphics[width=0.188\columnwidth]{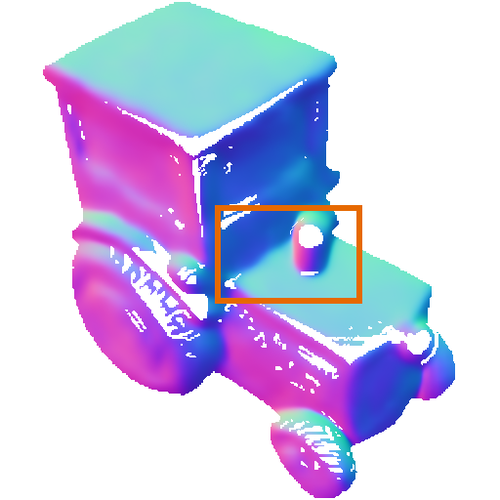} &
        \includegraphics[width=0.188\columnwidth]{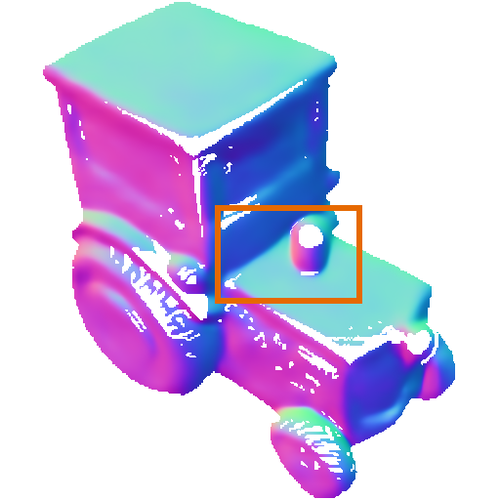} \\[1pt]
        \includegraphics[width=0.188\columnwidth]{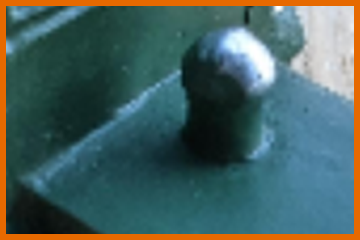} &
        \includegraphics[width=0.188\columnwidth]{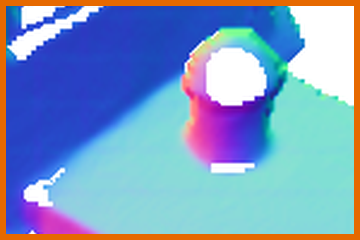} &
        \includegraphics[width=0.188\columnwidth]{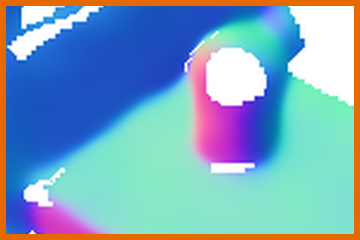} &
        \includegraphics[width=0.188\columnwidth]{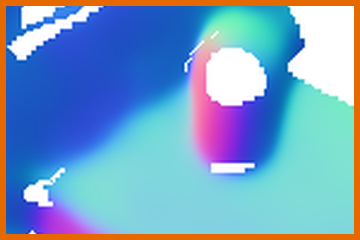} &
        \includegraphics[width=0.188\columnwidth]{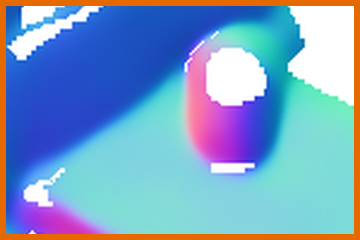}
    \end{tabular}
    \caption{\textbf{Qualitative camera-space surface normals on NAVI.}
    Predictions on held-out \texttt{Multiview} (\textit{top}) and \texttt{Wild} (\textit{bottom}) objects, with zoomed-in insets. \textit{Top (red box):} On the fire engine, DINOv3 \cite{simeoni2025dinov3} and MVFM \cite{segre2026multi} blur the cab roof step and recessed deck, whereas ours (LoRA DINOv3 $+B^{(1)}+B^{(2)}$) preserves their distinct orientations and sharp boundary. \textit{Bottom (orange box):} On the tractor's exhaust stack, ours better captures the cylindrical normal variation, which DINOv3 and MVFM fail to recover accurately.}
    \vspace{-4mm}
    \label{fig:qual_normals}
\end{figure}

\subsection{Surface normal estimation}
\label{sec:surface_normal_estimation}

We evaluate the geometric information retained by our representation through dense camera-space surface normal estimation. As camera-space normals transform with camera orientation, this task is particularly relevant for evaluating our rotation-equivariant features.

Following Probe3D \cite{el2024probing}, we train a DPT-style \cite{ranftl2021vision} convolutional probe on frozen features extracted from four transformer layers to predict surface normals from a single RGB image. We evaluate on NAVI \cite{jampani2023navi}, splitting multiview collections of the same objects into training, validation, and test sets, and additionally testing on images captured in the wild. Ground-truth camera-space normals are derived from depth, with invalid pixels excluded. All probes are trained for 25 epochs using AdamW (learning rate $10^{-4}$, batch size 8) at $512\times512$ resolution, with the best checkpoint selected by validation mean angular error.
We report mean and median angular error, the percentage of valid pixels with error below $11.25^\circ$, $22.5^\circ$, and $30^\circ$, and cross-view normal consistency. For the latter, we establish depth- and pose-consistent correspondences between held-out multiview images, rotate predicted normals into a common camera frame using the ground-truth relative rotation, and measure their angular discrepancy.

As shown in \cref{tab:normal_results}, augmenting DINOv3 with $B^{(1)}+B^{(2)}$ achieves a mean angular error of $16.44^\circ$, compared with $16.54^\circ$ for DINOv3 and $18.07^\circ$ for MVFM, while our adapted-backbone variant (LoRA DINOv3 $+B^{(1)}+B^{(2)}$) achieves $16.70^\circ$. Both variants achieve lower cross-view angular discrepancy than the baselines, reducing the error from $18.73^\circ$ for DINOv3 and $20.12^\circ$ for MVFM to $17.93^\circ$ and $18.45^\circ$, respectively (\cref{fig:qual_normals}).

These results indicate that our typed representation retains the strong geometric information of DINOv3 while improving the consistency of predicted surface normals.

\begin{table}[t]
    \centering
    \footnotesize
    \setlength{\tabcolsep}{3pt}
    \begin{tabular}{@{}lcccc@{}}
        \toprule
        Base model
        & \multicolumn{4}{c}{DPT} \\
        \cmidrule(lr){2-5}
        & $\ell_2$ $\downarrow$
        & Axis $\downarrow$
        & MAE $\downarrow$
        & $r$ $\uparrow$ \\
        \midrule

        Ours (DINOv3 $+B^{(2)}$)
        & \textbf{0.318}
        & \textbf{26.54}
        & \textbf{0.098}
        & \textbf{0.853} \\

        Ours (LoRA DINOv3 $+B^{(2)}$)
        & 0.320
        & 27.66
        & 0.100
        & 0.849 \\

        MVFM (pose-free)
        & 0.330
        & 27.16
        & 0.113
        & 0.815 \\

        MVFM-DINOv3 (posed)
        & 0.335
        & 29.06
        & 0.113
        & 0.823 \\

        DINOv3
        & 0.321
        & 27.12
        & 0.099
        & 0.850 \\

        \bottomrule
    \end{tabular}
    \caption{\textbf{Principal curvature anisotropy estimation on ABC.}
    Augmenting DINOv3 with degree-two features improves tensor prediction and DPT principal-axis accuracy relative to the pretrained backbone. Axis denotes angular error ($^\circ$), $\ell_2$ tensor error, MAE anisotropy magnitude error, and $r$ Pearson correlation.}
    \label{tab:curvature_results}
\end{table}

\subsection{Principal curvature anisotropy estimation}
\label{sec:principal_curvature}

We evaluate whether our degree-two features $B^{(2)}$
capture higher-order surface geometry through principal
curvature anisotropy estimation on the ABC dataset
\cite{koch2019abc}. Curvature anisotropy describes
differences in surface bending along principal directions.
We train pointwise and DPT probes on frozen features
using disjoint training and test objects. Evaluation
includes tensor prediction error, principal-axis angular
error, and anisotropy magnitude accuracy; further
details are provided in App.~\ref{app:eval_curvature}.

As shown in \cref{tab:curvature_results}, augmenting
DINOv3 with $B^{(2)}$ improves DPT tensor error
from 0.321 to 0.318 and principal-axis error from
$27.12^\circ$ to $26.54^\circ$, outperforming the MVFM
baselines in tensor prediction. 
Both variants of our representation outperform the MVFM baselines, whose tensor errors range from 0.330 to 0.335. 

These results suggest that degree-two features provide complementary geometric information, while preserving the strong curvature anisotropy prediction performance of pretrained DINOv3.

\section{Discussion}
\label{sec:discussion}

\paragraph{Design ablations.}
\cref{tab:design_ablation} compares our representation against pretrained DINOv3 and a shared-LoRA variant across semantic retrieval, geometric prediction, and curvature anisotropy prediction.
Separate LoRA adapters improve cross-view semantic retrieval over a shared LoRA backbone, while maintaining similar performance on normals and principal curvature anisotropy.
This suggests that branch-specific adaptation primarily benefits multiview consistency, while pretrained DINOv3 features provide complementary geometric information.

\begin{table}[t]
    \centering
    \footnotesize
    \setlength{\tabcolsep}{3pt}
    \begin{tabular}{lcccc}
        \toprule
        Method &
        \shortstack{NYUv2\\FG AP $\uparrow$} &
        \shortstack{NAVI\\Normal MAE ($^\circ$) $\downarrow$} &
        \shortstack{ABC\\ tensor error $\downarrow$} \\
        \midrule
        DINOv3 (frozen) &
        0.582 & 16.54 & 0.321 \\
        Ours (shared LoRA) &
        0.538 & \textbf{16.43} & 0.319 \\
        Ours (separate LoRA) &
        \textbf{0.604} & 16.44 & \textbf{0.318} \\
        \bottomrule
    \end{tabular}
    \caption{\textbf{Design ablations across downstream tasks.}
    Separate LoRA adapters improve semantic retrieval compared with a shared adapter, supporting branch-specific adaptation. NYUv2 reports cross-view foreground retrieval AP;
    NAVI reports camera-space normal mean angular error;
    and ABC reports curvature-anisotropy tensor $\ell_2$ error.
    }
    \vspace{-5mm}
    \label{tab:design_ablation}
\end{table}

\begin{figure}[h!]
    \centering
    \includegraphics[width=\columnwidth]{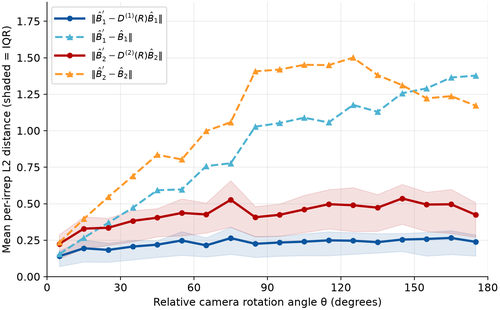}
    \caption{\textbf{Evaluation of $\SO(3)$ equivariance on held-out ScanNet++ scenes.}
    We measure mean per-copy $\ell_2$ distance on our features $\hat{B}_1 \equiv \bar{B}^{(1)}$ and $\hat{B}_2 \equiv \bar{B}^{(2)}$. Unrotated feature distances grow significantly with relative camera rotation $\theta$, whereas Wigner-aligned errors remain low and nearly flat up to $180^\circ$ (shaded bands denote interquartile range).}
    \vspace{-4mm}
    \label{fig:val_equivariance}
\end{figure}

\paragraph{Learned rotation equivariance.}
Since equivariance is learned rather than guaranteed by our architecture, we evaluate feature consistency at corresponding 3D points under the ground-truth relative rotation:
\begin{equation}
    \mathcal{E}_{\mathrm{eq}}^{(\ell)}
    =
    \mathbb{E}_{p,i,j,k}
    \left[
    \left\|
    \widehat B_{j,k}^{(\ell)}(p)
    -
    D^{(\ell)}(R_{ji})\widehat B_{i,k}^{(\ell)}(p)
    \right\|_2
    \right],
\end{equation}
where $\widehat B^{(\ell)}$ denotes features normalised independently within each irrep. Fig.~\ref{fig:val_equivariance} shows that Wigner-aligned errors remain low and nearly constant, indicating that our features approximately follow their prescribed rotation laws even under large viewpoint changes.

\paragraph{Limitations.}
Our method requires calibrated camera poses and depth-derived correspondences during training, restricting supervision to co-visible surfaces with reliable depth. It is therefore unsuitable for uncalibrated data or regions lacking reliable geometry, such as the sky, and does not explicitly address dynamic or non-rigid scenes. Moreover, equivariance is learned rather than guaranteed, potentially limiting generalisation to unseen rotations. Our representation also does not model view-dependent appearance, such as specularities and reflections, motivating future extensions to directional appearance.

\section{Conclusion}

We introduced typed multiview representations, a framework that moves beyond conventional feature invariance by explicitly separating view-invariant and rotation-equivariant information. Building on pretrained vision foundation models, our approach learns scalar, vector, and tensor features with distinct transformation properties under 3D rotations. Our experiments demonstrate that this separation can improve geometric understanding while preserving, and even enhancing, cross-view semantic consistency. 
\section*{LLM usage statement}

We used OpenAI's ChatGPT (GPT-5.5--6.1) and Codex to assist with research, implementation, and manuscript preparation. Codex was used for multi-step coding tasks, including implementing and debugging experimental pipelines, generating boilerplate code, and developing evaluation and visualisation scripts. ChatGPT was used to assist with experimental design, troubleshooting, interpretation of results, and refinement of research ideas. It was also used to generate and revise draft text, improve the clarity and readability of author-written material, assist with related work and citation preparation, and refine the formatting and presentation of LaTeX tables and figures. The manuscript was additionally provided to ChatGPT for reviewer-style feedback. No generative AI tools were used for dataset creation or annotation. The authors reviewed and verified the resulting content and take full responsibility for the scientific claims, implementations, experiments, citations, and conclusions presented in this work.

\section*{Acknowledgements}

This work was supported in part by the Engineering and Physical Sciences Research Council (EPSRC) through a Vacation Internship. We acknowledge the EuroHPC Joint Undertaking for awarding us access to LUMI at CSC, Finland (project EHPC-DEV-2026D07-088).

{
    \small
    \bibliographystyle{ieeenat_fullname}
    \bibliography{main}
}

\clearpage
\maketitlesupplementary
\appendix

\noindent This supplementary material is organised as follows:\\
\noindent \textbf{App.~\ref{app:qualitative}} presents additional qualitative results.\\
\noindent \textbf{App.~\ref{app:representation_analysis}} analyses learned equivariance and the roles of individual feature types.\\
\noindent \textbf{App.~\ref{app:ablations}} examines architectural choices, regularisation, and feature capacity.\\
\noindent \textbf{App.~\ref{app:robustness}} studies statistical reliability and transfer across backbones.\\
\noindent \textbf{App.~\ref{app:implementation}} provides implementation and training details.\\
\noindent \textbf{App.~\ref{app:evaluation_details}} documents the downstream evaluation protocols.
\noindent References follow the numbering of the main paper.

\begin{figure*}[t]
    \centering
    \footnotesize
    \setlength{\tabcolsep}{3pt}
    \renewcommand{\arraystretch}{0.9}
    \begin{tabular}{@{}lcccc@{}}
        & Input RGB
        & Invariant $A$
        & Vector $B^{(1)}$
        & Tensor $B^{(2)}$ \\[3pt]
        \raisebox{0.035\textwidth}{%
            \rotatebox{90}{\scriptsize View 1 ($\theta{=}0.0^\circ$)}} &
        \includegraphics[width=0.172\textwidth]{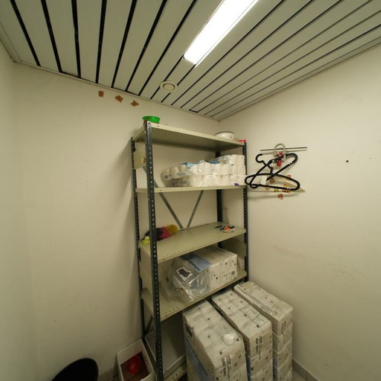} &
        \includegraphics[width=0.172\textwidth]{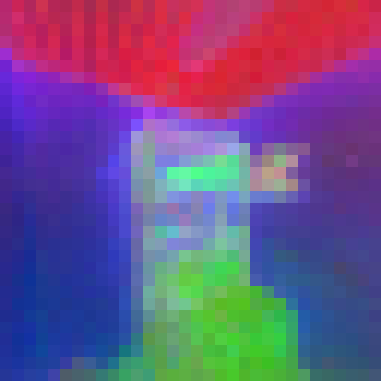} &
        \includegraphics[width=0.172\textwidth]{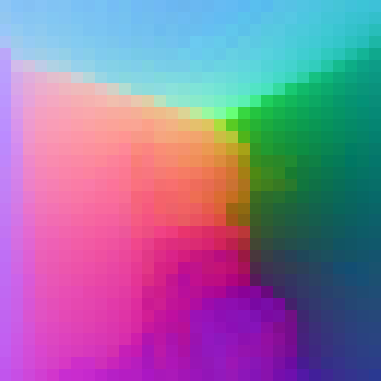} &
        \includegraphics[width=0.172\textwidth]{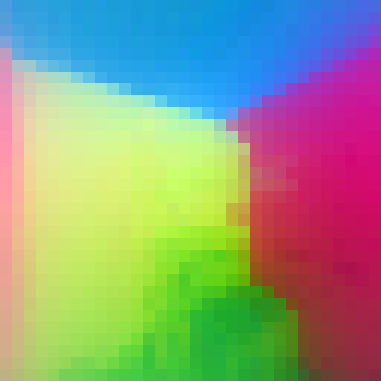} \\[3pt]

        \raisebox{0.035\textwidth}{%
        \rotatebox{90}{\scriptsize View 2 ($\theta{=}79.9^\circ$)}} &
        \includegraphics[width=0.172\textwidth]{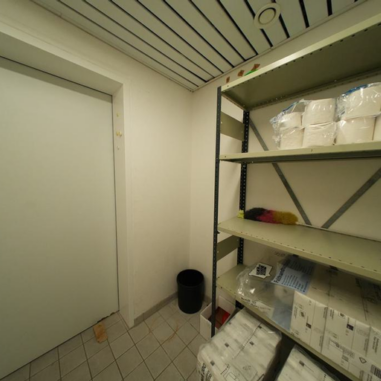} &
        \includegraphics[width=0.172\textwidth]{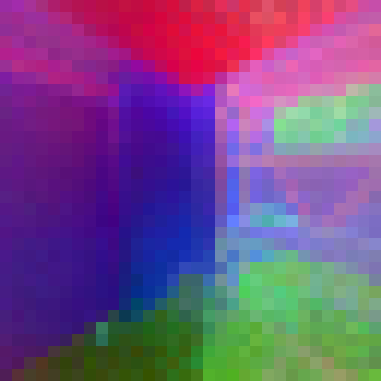} &
        \includegraphics[width=0.172\textwidth]{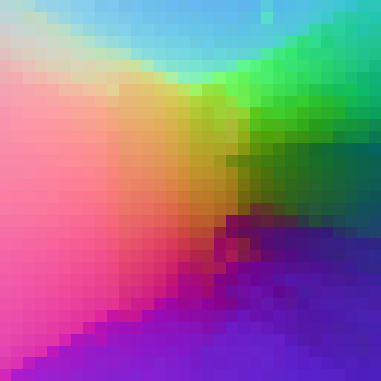} &
        \includegraphics[width=0.172\textwidth]{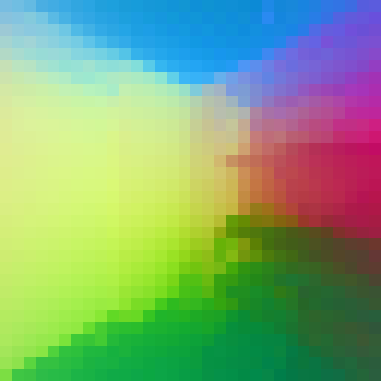} \\[3pt]

        \raisebox{0.043\textwidth}{%
        \rotatebox{90}{\scriptsize View 2 aligned}} &
        \includegraphics[width=0.172\textwidth]{figs/exp/pca/3e928_r4_rgb.png} &
        \includegraphics[width=0.172\textwidth]{figs/exp/pca/3e928_r4_A.png} &
        \includegraphics[width=0.172\textwidth]{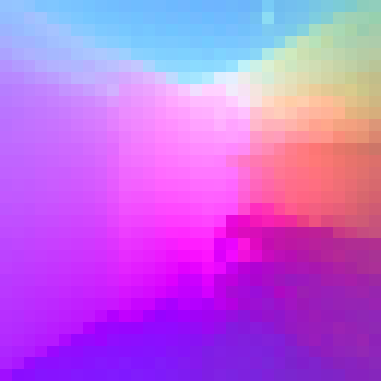} &
        \includegraphics[width=0.172\textwidth]{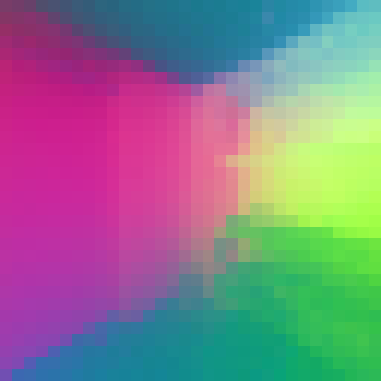}
    \end{tabular}

    \caption{
        \textbf{PCA visualisation of learned typed features across a wide camera rotation.}
        We visualise features from two views of a held-out ScanNet++ validation scene separated by a $79.9^\circ$ camera rotation, using a shared PCA basis for each feature type.
        The invariant scalar branch $A$ consistently represents 3D scene structures across viewpoints, assigning similar green colours to the shelving unit and stacked boxes despite their shift towards the right edge of View 2.
        In contrast, the vector $B^{(1)}$ and tensor $B^{(2)}$ features vary with camera orientation.
        After transforming the View 2 features into the coordinate frame of View 1 using $D^{(1)}(R_{12})$ and $D^{(2)}(R_{12})$, respectively, their colours become more consistent across views.
        For example, the wall behind the shelving unit becomes coral-coloured in $B^{(1)}$ and yellow in $B^{(2)}$, matching its appearance in the corresponding View 1 feature maps.
    }
    \label{fig:typed_pca}
\end{figure*}

\section{Additional qualitative results}
\label{app:qualitative}

\subsection{Visualisation of learned typed features}
\label{app:qual_features}

\Cref{fig:typed_pca} visualises the learned invariant and equivariant features across two views of a held-out ScanNet++ scene using principal component analysis (PCA). For each feature type, we fit a three-component PCA jointly to both views, normalising $A$ across channels and each $B^{(1)}$ and $B^{(2)}$ feature copy independently. The same PCA basis and colour scale are used before and after rotation alignment.

The invariant features $A$ exhibit similar spatial colour patterns across viewpoints, whereas $B^{(1)}$ and $B^{(2)}$ vary with camera orientation. After transforming the geometric features of View 2 into the reference camera frame, their colour patterns become more consistent with View 1, particularly on the wall behind the shelving unit. These visualisations illustrate the distinct transformation behaviours encouraged by our typed representation; quantitative equivariance is evaluated separately in \cref{app:quant_equivariance}.

\subsection{Cross-view semantic segmentation}
\label{app:qual_semantics}

\begin{figure*}[t]
    \centering
    \footnotesize
    \setlength{\tabcolsep}{1.4pt}
    \renewcommand{\arraystretch}{0.85}
    \begin{tabular}{ccccccc}
        View 1 ($\star$) & View 2 RGB & Target GT & DINOv3 & MVFM (pose-free) & MVFM (DINOv3) & Ours ($A$) \\[2pt]
        \includegraphics[width=0.136\textwidth]{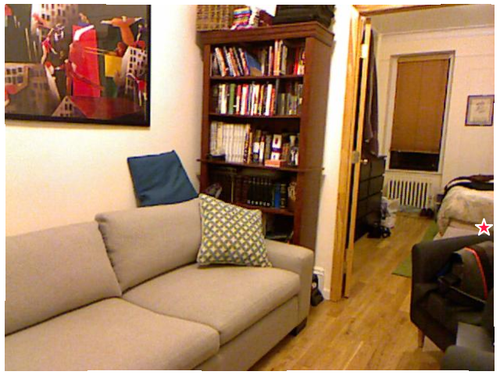} &
        \includegraphics[width=0.136\textwidth]{figs/exp/semantics/nyu_bed_view2.png} &
        \includegraphics[width=0.136\textwidth]{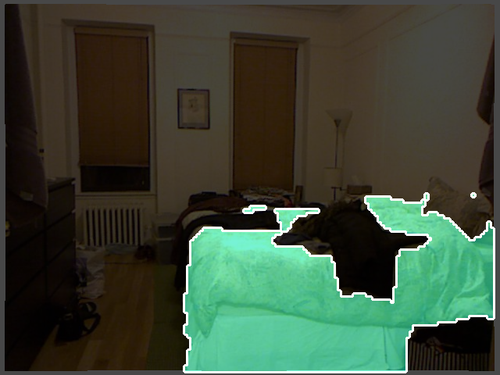} &
        \includegraphics[width=0.136\textwidth]{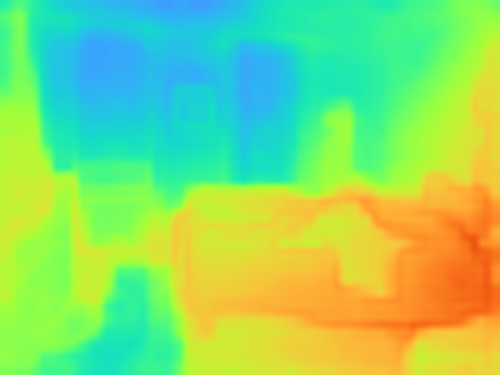} &
        \includegraphics[width=0.136\textwidth]{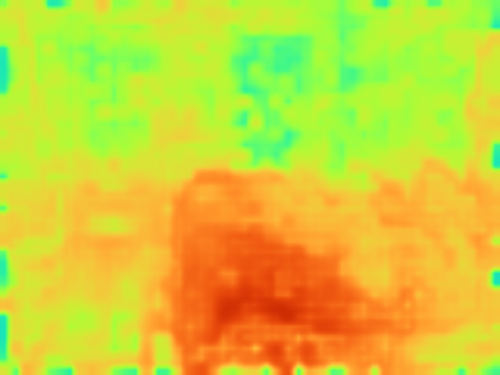} &
        \includegraphics[width=0.136\textwidth]{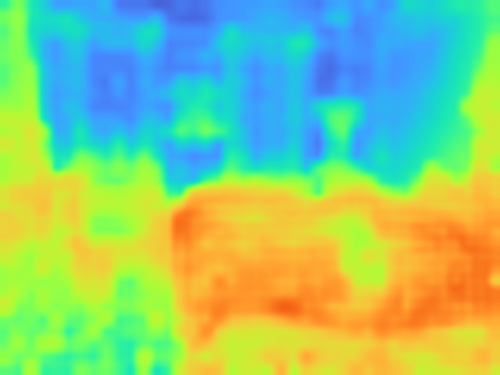} &
        \includegraphics[width=0.136\textwidth]{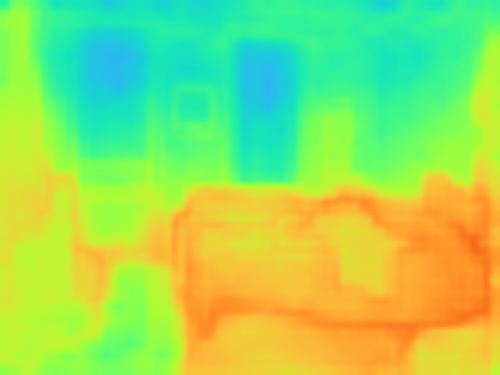} \\[2pt]
        \includegraphics[width=0.136\textwidth]{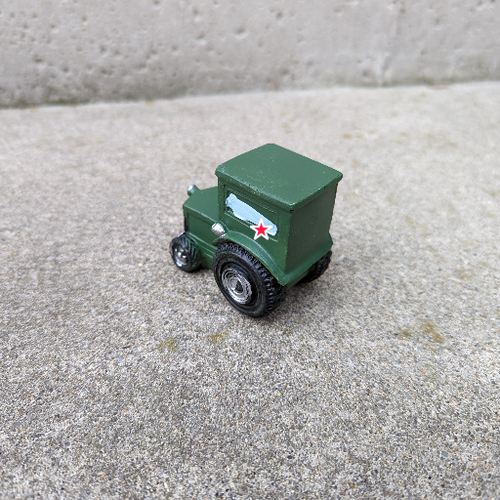} &
        \includegraphics[width=0.136\textwidth]{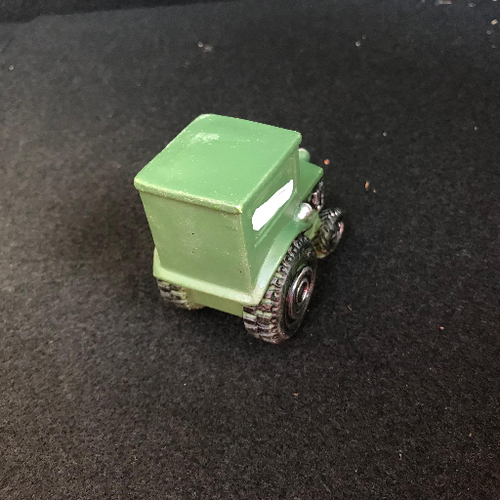} &
        \includegraphics[width=0.136\textwidth]{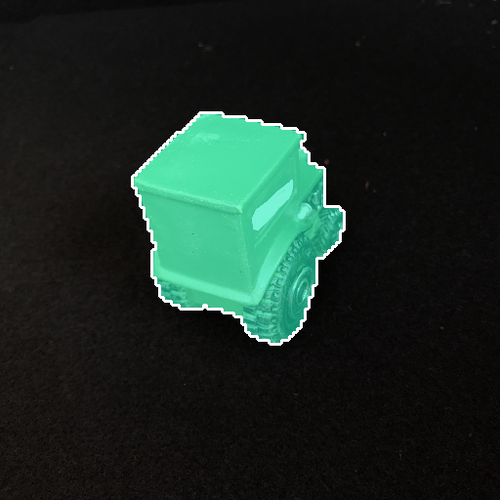} &
        \includegraphics[width=0.136\textwidth]{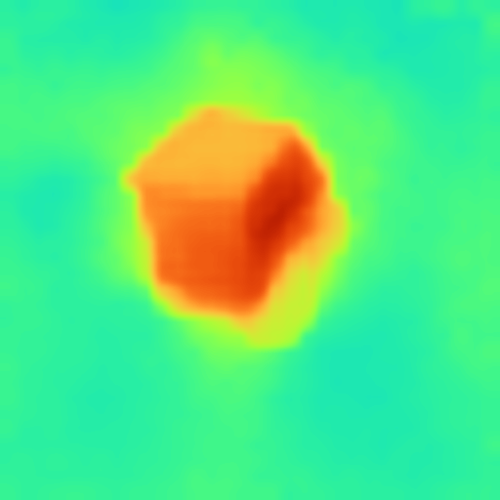} &
        \includegraphics[width=0.136\textwidth]{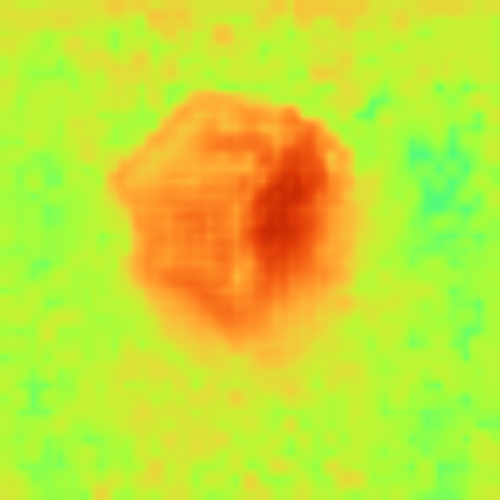} &
        \includegraphics[width=0.136\textwidth]{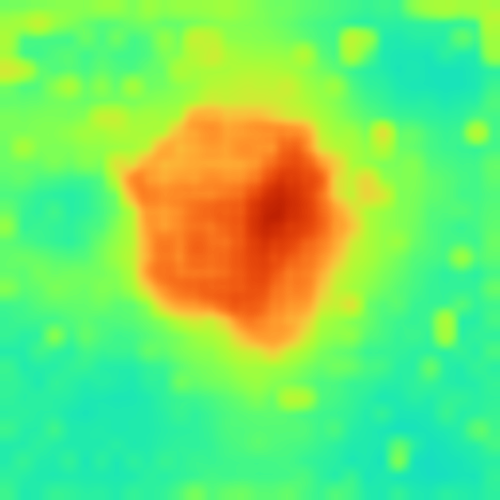} &
        \includegraphics[width=0.136\textwidth]{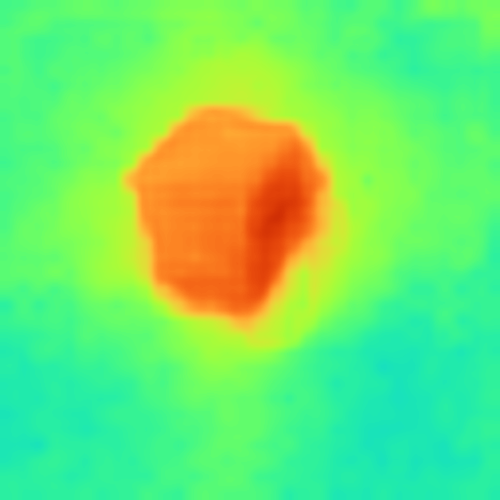}
    \end{tabular}
    \caption{\textbf{Qualitative cross-view semantic segmentation.}
    Given a single query click ($\star$) in View 1, we compare its feature with features in View 2 and visualise the resulting dense cosine similarity heatmaps on NYUv2 (\textit{top}, query: \texttt{bed}) and NAVI \texttt{Wild} (\textit{bottom}, query: \texttt{tractor}). DINOv3 spills similarity onto surrounding bedroom walls, while pose-free MVFM exhibits background clutter under illumination and surface changes. Our invariant branch $A$ isolates the queried object cleanly across wide viewpoint and background shifts.}
    \label{fig:qual_semantics}
\end{figure*}

\Cref{fig:qual_semantics} illustrates the training-free point-query retrieval protocol described in \cref{sec:cross_view_semantic_segmentation}. On NYUv2, the bed query retrieves a semantic category across an indoor scene; on NAVI, the tractor query identifies the foreground of an object seen from another viewpoint. Our invariant features yield similarity maps that are more spatially concentrated on the queried regions, whereas MVFM exhibits additional high-similarity patches in the background. These examples are consistent with the higher query-averaged AP reported in \cref{tab:crossview_segmentation}.

\subsection{Principal curvature anisotropy}
\label{app:qual_curvature}

\begin{figure*}[t]
    \centering
    \footnotesize
    \setlength{\tabcolsep}{2.0pt}
    \begin{tabular}{ccccc}
        {\scriptsize Input / $\ell{=}2$} & {\scriptsize GT} & {\scriptsize DINOv3} & {\scriptsize MVFM} & {\scriptsize Ours} \\[2pt]
        \includegraphics[width=0.188\textwidth]{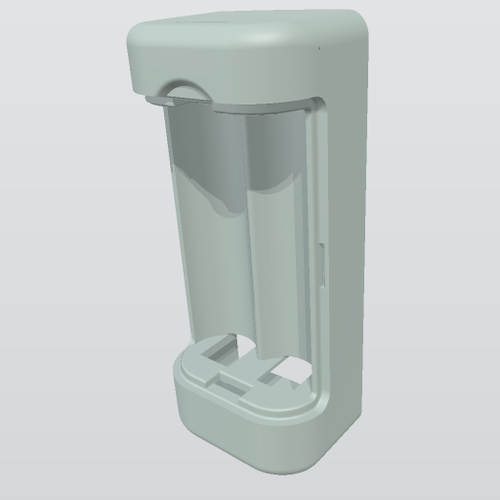} &
        \includegraphics[width=0.188\textwidth]{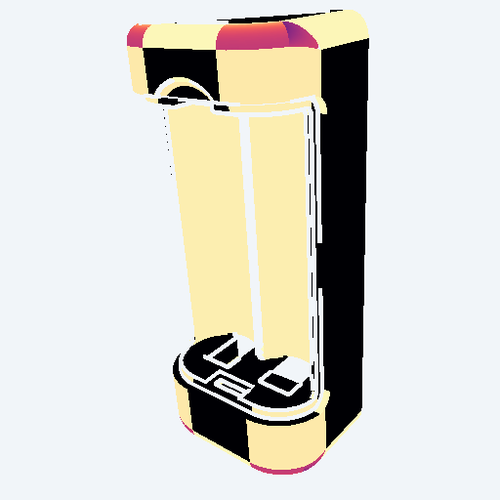} &
        \includegraphics[width=0.188\textwidth]{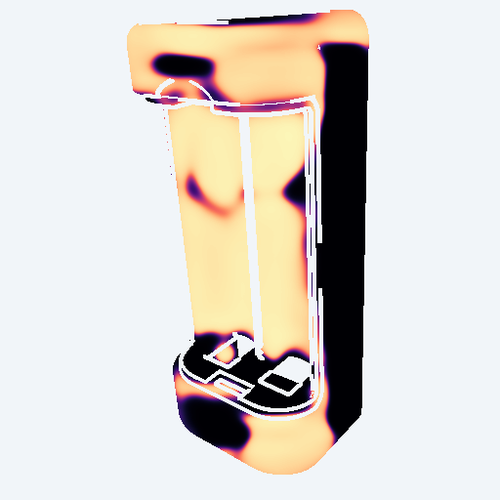} &
        \includegraphics[width=0.188\textwidth]{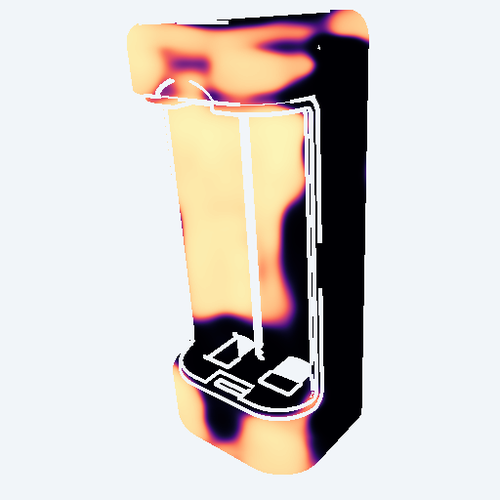} &
        \includegraphics[width=0.188\textwidth]{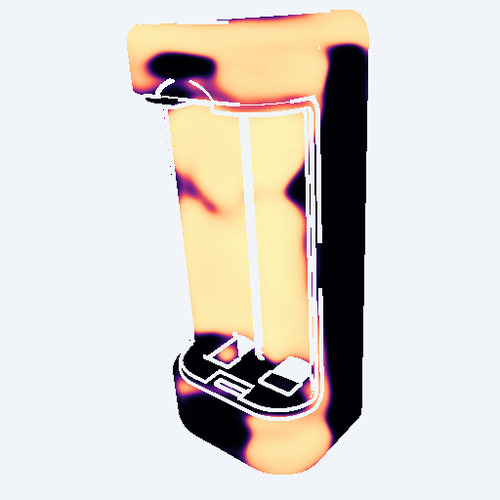} \\[2pt]
        \includegraphics[width=0.188\textwidth]{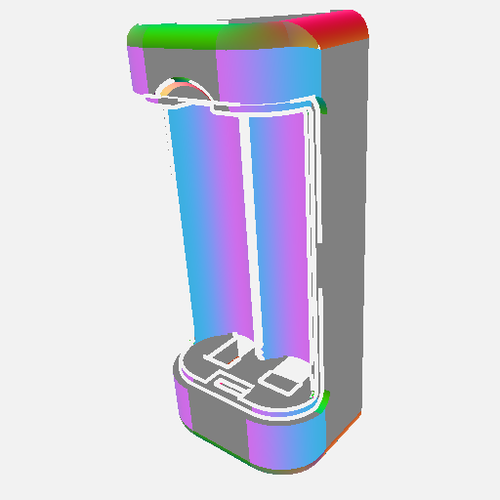} &
        \includegraphics[width=0.188\textwidth]{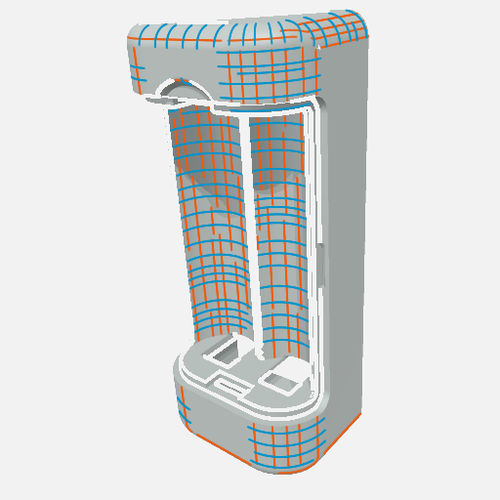} &
        \includegraphics[width=0.188\textwidth]{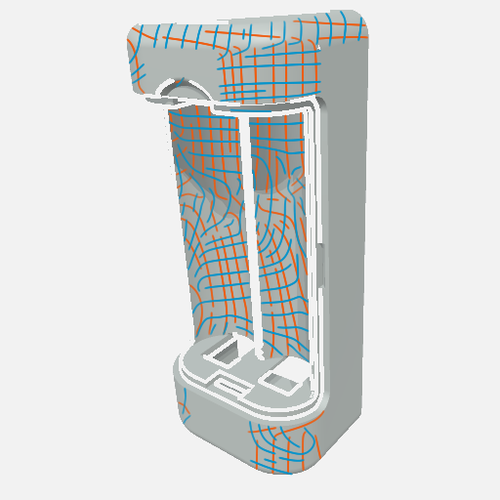} &
        \includegraphics[width=0.188\textwidth]{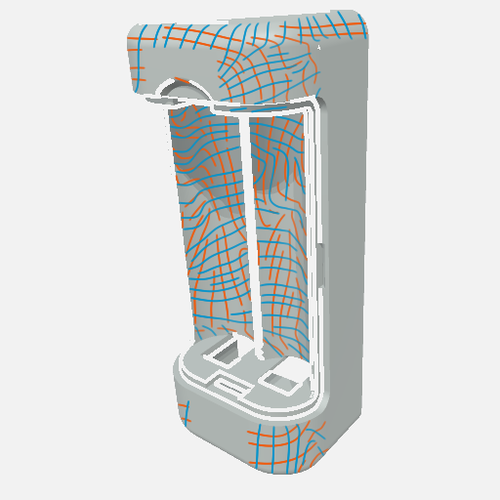} &
        \includegraphics[width=0.188\textwidth]{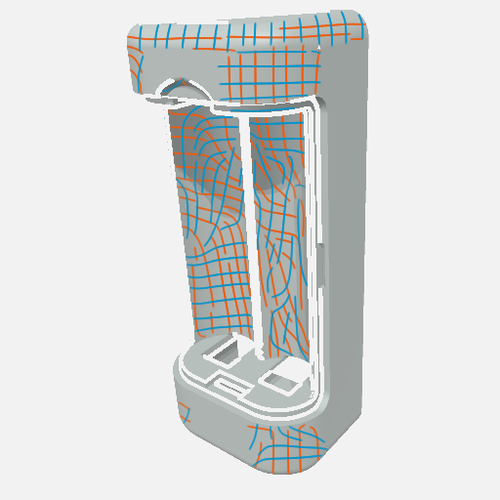}
    \end{tabular}
    \caption{\textbf{Qualitative principal curvature prediction on ABC.}
    \textit{Top:} shaded CAD input and scalar curvature anisotropy $\alpha \in [0, 1]$ (dark = flat/umbilic, bright = anisotropic). \textit{Bottom:} ground-truth $\ell=2$ tensor colour map (left) and 3D principal curvature streamlines (orange $d_1$, cyan $d_2$) on held-out CAD model. DINOv3 bleeds false anisotropy onto the umbilic top cap and MVFM washes out the upper cavity rim with twisted streamlines, whereas our representation (LoRA DINOv3 $+B^{(2)}$) keeps flat/umbilic surfaces dark and traces clean orthogonal streamlines along the cylindrical cavity.}
    \label{fig:qual_curvature}
\end{figure*}

\Cref{fig:qual_curvature} shows both the magnitude and orientation of curvature anisotropy on a held-out ABC object. The scalar map $\alpha$ measures the relative difference between the principal curvatures: dark regions are locally planar or nearly isotropic, while brighter regions bend more strongly in one principal direction than the other. The overlaid curves follow the two predicted principal-axis fields. Each curve represents an \emph{unoriented axis}, so reversing its direction leaves the geometry unchanged. We display these curves only where anisotropy is large enough for the axes to be meaningful. The figure complements the tensor and axis errors in \cref{tab:curvature_results}.

\section{Analysis of learned typed representations}
\label{app:representation_analysis}

\subsection{Further quantitative evaluation of rotation equivariance}
\label{app:quant_equivariance}

In \cref{sec:discussion}, we evaluate learned equivariance through the per-irrep feature distances before and after rotation alignment. 
Here, we complement this analysis by directly measuring cross-view cosine similarity under the prescribed transformation law. For corresponding 3D points in views $i$ and $j$, we compute
\begin{equation}
  s_\ell(R) =
  \frac{1}{Nm_\ell}
  \sum_{n=1}^{N}\sum_{k=1}^{m_\ell}
  \cos\!\left(
    D^{(\ell)}(R)b^{(\ell)}_{i,n,k},
    b^{(\ell)}_{j,n,k}
  \right),
  \label{eq:app_rotation_score}
\end{equation}
where $b^{(\ell)}_{i,n,k}$ is the $k$-th degree-$\ell$ feature copy at correspondence $n$, and $m_\ell$ is the number of copies. Each copy is normalised independently. We compare unrotated features, $s_\ell(I)$, with features aligned by the ground-truth relative rotation, $s_\ell(R_{ji})$.

\begin{table}[t]
\centering
\caption{\textbf{Direct evaluation of rotation equivariance.}
Mean per-copy cosine similarity before (Unrot.) and after (Aligned) applying the ground-truth rotation. Extreme pairs have $\theta\geq120^\circ$.}
\label{tab:cosine_similarity_equiv}
\setlength{\tabcolsep}{5pt}
\small
\begin{tabular}{lcccc}
\toprule
 & \multicolumn{2}{c}{$B^{(1)}$ cosine $\uparrow$}
 & \multicolumn{2}{c}{$B^{(2)}$ cosine $\uparrow$} \\
Pairs & Unrot. & Aligned & Unrot. & Aligned \\
\midrule
ScanNet++ (all) & 0.312 & \textbf{0.973} & 0.128 & \textbf{0.936} \\
ScanNet++ ($\geq120^\circ$) & $-0.061$ & \textbf{0.972} & 0.125 & \textbf{0.931} \\
NAVI (all) & 0.770 & \textbf{0.817} & 0.448 & \textbf{0.568} \\
NAVI ($\geq120^\circ$) & 0.662 & \textbf{0.801} & 0.244 & \textbf{0.541} \\
\bottomrule
\end{tabular}
\end{table}

\Cref{tab:cosine_similarity_equiv} reports results on held-out ScanNet++ scenes (1,280 pairs) and out-of-distribution NAVI objects (1,908 pairs), including 440 and 702 extreme-angle pairs, respectively. On ScanNet++, applying the ground-truth rotation raises cosine similarity from $0.312$ to $0.973$ for $B^{(1)}$ and from $0.128$ to $0.936$ for $B^{(2)}$. This high agreement persists at rotations exceeding $120^\circ$, where unrotated similarities are substantially lower. The features therefore do not simply remain invariant across viewpoints, but change in a manner consistent with their prescribed rotation transformations.

On NAVI, the same behaviour is observed with weaker alignment: cosine similarity improves from $0.770$ to $0.817$ for $B^{(1)}$ and from $0.448$ to $0.568$ for $B^{(2)}$. The distinction becomes clearer at extreme angles, particularly for $B^{(2)}$, where similarity rises from $0.244$ to $0.541$. This suggests that the learned transformation behaviour generalises beyond ScanNet++, although with reduced accuracy.

These findings reinforce the main-paper results in \cref{fig:val_equivariance}. While the feature-distance analysis measures the residual error after rotation alignment, the cosine comparison highlights the distinction between invariant and equivariant behaviour: corresponding features become substantially more consistent when transformed according to their assigned $\SO(3)$ representations. Together, these evaluations provide strong empirical evidence of learned rotation equivariance on ScanNet++, with weaker but positive evidence of cross-domain transfer. The downstream probes in \cref{app:components} separately assess whether these features encode useful geometric information.

\begin{table*}[t]
    \centering
    \footnotesize
    \setlength{\tabcolsep}{6pt}
    \begin{tabular}{@{}lccc@{}}
        \toprule
        Frozen features & Normal MAE ($^\circ$) $\downarrow$ & Curvature tensor $\ell_2$ $\downarrow$ & Curvature axis ($^\circ$) $\downarrow$ \\
        \midrule
        
        $F$ & 16.54 & 0.321 & 27.12 \\
        Task-selected subsets & 16.44 & \textbf{0.318} & 26.54 \\
        $A+B^{(1)}+B^{(2)}$ & 17.62 & 0.342 & 28.02 \\
        $F+A+B^{(1)}+B^{(2)}$ & \textbf{16.30} & 0.319 & \textbf{26.36} \\
        
        \bottomrule
    \end{tabular}
    \caption{\textbf{General-purpose utility without task-specific feature selection.}
    Task-selected subsets use $F+B^{(1)}+B^{(2)}$ for NAVI normal prediction and $F+B^{(2)}$ for ABC curvature prediction. The complete representation concatenates all feature blocks (4992 channels) and uses the same input representation for both tasks, with an independently trained DPT probe for each. All feature extractors remain frozen.}
    \label{tab:app_components_unified}
\end{table*}

\subsection{Feature component ablations across downstream tasks}
\label{app:components}

We investigate the contribution of each learned feature type to downstream geometric understanding, whether their benefits can be explained by increased feature dimensionality, and whether a single representation performs well across tasks without task-specific component selection. We consider invariant scalars $A$, degree-one features $B^{(1)}$, and degree-two features $B^{(2)}$. Throughout this section, $F$ denotes the original frozen DINOv3 features.

\begin{table*}[!htbp]
    \centering
    \footnotesize
    \setlength{\tabcolsep}{4pt}
    \begin{tabular}{@{}lcccc@{}}
        \toprule
        Frozen features & NYUv2 FG AP $\uparrow$ & NAVI normal MAE ($^\circ$) $\downarrow$ & ABC tensor $\ell_2$ $\downarrow$ & ABC axis ($^\circ$) $\downarrow$ \\
        \midrule
        DINOv3 & 0.582 & 16.54 & 0.321 & 27.12 \\
        DINOv3 $+A$ & \textbf{0.596} & 16.39 & \textbf{0.316} & 26.60 \\
        DINOv3 $+B^{(1)}$ & 0.542 & 16.44 & 0.320 & 26.98 \\
        DINOv3 $+B^{(2)}$ & 0.507 & 16.44 & 0.318 & 26.54 \\
        DINOv3 $+B^{(1)}+B^{(2)}$ & 0.479 & 16.44 & 0.326 & 26.93 \\
        DINOv3 $+A+B^{(1)}+B^{(2)}$ & 0.504 & \textbf{16.30} & 0.319 & \textbf{26.36} \\
        \bottomrule
    \end{tabular}
    \caption{\textbf{Downstream utility of typed feature components.}
    Each row concatenates the indicated learned features with descriptors from the original frozen DINOv3 backbone. All feature extractors remain frozen; only the input feature combination changes. Semantic retrieval is evaluated directly using cosine similarity, while normal and curvature anisotropy prediction use independently trained probes.}
    \label{tab:app_components}
\end{table*}

\paragraph{Contribution of individual components.}

Table~\ref{tab:app_components} isolates the downstream effect of appending each learned feature component to frozen DINOv3 descriptors.
For pose-free cross-view semantic retrieval, where target pixels are ranked by cosine similarity, adding the view-invariant scalar branch $A$ ($\ell=0$) improves NYUv2 foreground AP from $0.582$ to $0.596$.
Conversely, appending unrotated equivariant features reduces retrieval AP ($0.542$ with $+B^{(1)}$, $0.507$ with $+B^{(2)}$, and $0.479$ with $+B^{(1)}+B^{(2)}$), with the steeper drop for $B^{(2)}$ consistent with the higher angular frequency of $\ell=2$ components under camera rotation. These results support the interpretation that $B^{(1)}$ and $B^{(2)}$ encode pose-dependent geometry that should remain separated from $A$ during unposed matching.

For camera-space geometric prediction with learned probes, each typed component reduces both the surface normal error and the principal-axis angular error relative to DINOv3.
On ABC principal curvature, the $+B^{(2)}$ branch yields stronger directional gains than the vector branch $+B^{(1)}$ ($26.54^\circ$ vs.\ $26.98^\circ$ axis error, $0.318$ vs.\ $0.320$ tensor $\ell_2$), while $+A$ provides complementary multiview surface context ($0.316$ tensor $\ell_2$, $16.39^\circ$ normal MAE).
Combining all three components ($\text{DINOv3}+A+B^{(1)}+B^{(2)}$) achieves the lowest surface normal error ($16.30^\circ$) and principal curvature axis error ($26.36^\circ$), demonstrating that invariant and higher-order equivariant branches capture complementary geometric cues.

\paragraph{A unified representation across geometry tasks.}
The preceding results identify different feature subsets as beneficial for different tasks. This raises the question of whether a single feature representation can perform well across tasks without task-specific component selection. We therefore evaluate the complete feature set $F+A+B^{(1)}+B^{(2)}$ on both normal and curvature prediction.

\Cref{tab:app_components_unified} shows that the complete representation performance is comparable to or better than both frozen DINOv3 and the task-selected subsets across all three metrics. Relative to $F$, normal MAE decreases from $16.54^\circ$ to $16.30^\circ$, curvature tensor error from $0.321$ to $0.319$, and curvature-axis error from $27.12^\circ$ to $26.36^\circ$. Importantly, these gains require no task-specific feature selection: the same feature combination is supplied to both downstream probes. 

Conversely, the learned features $A+B^{(1)}+B^{(2)}$ alone underperform even the original frozen backbone. This suggests that, while the typed components capture useful additional information, they do not fully preserve the general-purpose information encoded by DINOv3. Rather than replacing the pretrained representation, the learned components are most effective as complementary features, enriching its existing information with explicitly structured multiview and geometric cues.

\paragraph{Utility of degree-two features.}
Since each degree-two irrep contains five channels, compared with three for degree one, improvements from combining $B^{(1)}$ and $B^{(2)}$ could arise from increased feature capacity. To control for geometric feature dimensionality, we compare the complete geometric representation against a widened $B^{(1)}$-only model, retrained without $B^{(2)}$ and evaluated at the same training step. Both models provide 3072 geometric channels, concatenated with $F$, and use DPT probes with identical parameter counts.

\begin{table*}[t]
    \centering
    \footnotesize
    \setlength{\tabcolsep}{5pt}
    \begin{tabular}{@{}lcccc@{}}
        \toprule
        Geometric features & Channels & Normal MAE ($^\circ$) $\downarrow$ & MV consistency ($^\circ$) $\downarrow$ & $180^\circ$ roll ($^\circ$) $\downarrow$ \\
        \midrule
        $B^{(1)}(384)$ & 1152 & 16.44 & 18.29 & 30.81 \\
        $B^{(1)}(1024)$ & 3072 & \textbf{16.43} & 18.17 & 30.99 \\
        $B^{(1)}(384)+B^{(2)}(384)$ & 3072 & 16.44 & \textbf{17.93} & \textbf{30.32} \\
        \bottomrule
    \end{tabular}
    \caption{\textbf{Degree-two features improve geometric consistency beyond widening degree-one features.}
    All configurations concatenate the indicated geometric features with frozen DINOv3 descriptors. We report NAVI normal prediction error, cross-view normal consistency error, and prediction error under a $180^\circ$ camera roll. Parentheses denote irrep multiplicities. The final two rows match geometric output dimensionality and normal-probe parameter count, but differ in total representation-training parameters 
    due to the additional $B^{(2)}$ branch.}
    \label{tab:app_b2_capacity}
\end{table*}

As shown in \cref{tab:app_b2_capacity}, the combined $B^{(1)}+B^{(2)}$ representation improves multiview normal consistency from $18.17^\circ$ to $17.93^\circ$ and $180^\circ$ roll error from $30.99^\circ$ to $30.32^\circ$ relative to the equally wide $B^{(1)}$-only model. Single-view normal accuracy remains effectively unchanged ($16.44^\circ$ versus $16.43^\circ$). Thus, simply widening the degree-one representation does not reproduce the consistency improvements obtained by incorporating degree-two features. Although the models differ in their representation-training parameter counts, these results support the utility of combining distinct geometric feature types rather than allocating all geometric capacity to degree-one features.

\section{Additional ablation studies}
\label{app:ablations}

\subsection{Shared versus separate LoRA adaptation}
\label{app:lora_ablation}

Our architecture employs separate LoRA adapters for the invariant ($A$) and equivariant ($B^{(1)}$, $B^{(2)}$) branches, while sharing the frozen DINOv3 backbone weights. This allows each branch to adapt independently to its respective supervision, avoiding potentially conflicting updates from the invariance and equivariance objectives. However, separate adaptation introduces additional trainable parameters and requires three sequential backbone forwards rather than a single adapter-conditioned pass. We therefore investigate whether its benefits arise simply from increased parameter capacity.

\paragraph{Effect of branch-specific adaptation.}
As shown in \Cref{tab:design_ablation}, separate LoRA improves NYUv2 foreground AP from $0.538$ to $0.604$ over shared LoRA ($+0.066$), also outperforming frozen DINOv3 ($0.582$). Geometric performance is largely unchanged: separate and shared adaptation achieve normal errors of $16.44^\circ$ and $16.43^\circ$, respectively, while tensor error decreases marginally from $0.319$ to $0.318$. These results suggest that the primary benefit of separate adaptation is improved invariant feature quality, rather than a substantial improvement in downstream geometric prediction.

\paragraph{Controlling for trainable parameter count.}
To determine whether this improvement is explained by increased capacity, we compare shared and separate LoRA under matched parameter budgets in \Cref{tab:separate_lora_parameters}. All variants use the same frozen DINOv3 weights, projector architecture, training data, and optimisation budget. With approximately $7.8$M trainable parameters, separate LoRA (3 adapters, $r=5$) reduces NAVI Wild correspondence error from $0.1265$ to $0.0949$ and improves NYUv2 foreground AP from $0.538$ to $0.604$ relative to shared LoRA ($r=16$). Crucially, when both variants have exactly $8{,}410{,}368$ trainable parameters, separate LoRA (3 adapters, $r=16$) again outperforms shared LoRA ($r=48$), reducing correspondence error from $0.1352$ to $0.0979$ and increasing foreground AP from $0.531$ to $0.604$.

These consistent improvements under matched parameter budgets indicate that the benefit of separate adaptation cannot be attributed solely to additional trainable parameters. Instead, the results are consistent with branch-specific adaptation reducing interference between objectives that impose different transformation requirements. Although separate LoRA incurs additional computation, it provides a more effective allocation of trainable capacity for learning complementary invariant and equivariant representations.

\begin{table*}[t]
\centering
\footnotesize
\begin{tabular}{lccc}
\toprule
Adapters & Trainable parameters &
NAVI Wild correspondence $\downarrow$ &
NYUv2 foreground AP $\uparrow$ \\
\midrule
Shared, $r=16$ & 7,820,544 & 0.1265 & 0.538 \\
Separate, 3 adapters, $r=5$ & 7,802,112 &
\textbf{0.0949} & \textbf{0.604} \\
\midrule
Shared, $r=48$ & 8,410,368 & 0.1352 & 0.531 \\
Separate, 3 adapters, $r=16$ & 8,410,368 &
\textbf{0.0979} & \textbf{0.604} \\
\bottomrule
\end{tabular}
\caption{\textbf{Effect of separate LoRA adaptation under matched parameter budgets.}
Shared and separate LoRA variants use identical frozen DINOv3 weights,
projector architectures, training data, and optimisation budgets.
Separate adaptation consistently improves correspondence and semantic
retrieval, including when trainable parameter counts are exactly matched.
Parameter matching does not control for the additional backbone forwards
required by separate adaptation.}
\label{tab:separate_lora_parameters}
\end{table*}

\subsection{Ablation of the invariant learning objective}
\label{app:semantic_reg}

We ablate the invariant learning objective to determine whether improvements arise from additional trainable capacity or from the proposed supervision. All adapted variants use the same architecture with 1,919,232 trainable $A$-stream parameters, and all trained variants use identical training data and budgets. We evaluate both point correspondence on NAVI Wild and cross-view semantic retrieval on NYUv2 to assess the effects on geometric localisation and semantic discrimination.

\begin{table}[t]
    \centering
    \footnotesize
    \setlength{\tabcolsep}{4pt}
    \begin{tabular}{@{}lcc@{}}
        \toprule
        $A$-stream objective
        & NAVI Wild $\downarrow$
        & NYUv2 AP $\uparrow$ \\
        \midrule
        Frozen DINOv3
        & 0.1108 & 0.582 \\
        Untrained adapter + projector
        & 0.1108 & 0.582 \\
        $\mathcal{L}_{\mathrm{sim}}$ only
        & 0.1105 & 0.582 \\
        $\mathcal{L}_{\mathrm{corr}}$ only
        & 0.1072 & 0.465 \\
        $\mathcal{L}_{\mathrm{corr}} + 0.75\mathcal{L}_{\mathrm{sim}}$
        & \textbf{0.0979} & \textbf{0.604} \\
        \bottomrule
    \end{tabular}
    \caption{\textbf{Ablation of the invariant objective.}
    NAVI Wild mean normalised correspondence error and NYUv2 cross-view foreground point-query AP. All adapted variants have identical $A$-stream capacity (1,919,232 trainable parameters), and trained variants share the same data and training budget. Correspondence supervision alone improves localisation but degrades semantic discrimination, whereas combining it with pretrained similarity preservation yields the best performance on both tasks.}
    \label{tab:app_semreg}
\end{table}

Table~\ref{tab:app_semreg} shows that the improvements cannot be attributed to increased parameter capacity alone: the untrained adapter and projector reproduce the frozen DINOv3 baseline, while similarity regularisation alone yields negligible changes. Optimising $\mathcal{L}_{\mathrm{corr}}$ independently reduces correspondence error from 0.1108 to 0.1072, but substantially degrades NYUv2 AP from 0.582 to 0.465. This suggests that correspondence localisation alone does not preserve the semantic relationships encoded by pretrained DINOv3.

Combining correspondence supervision with similarity regularisation resolves this trade-off, achieving the lowest correspondence error (0.0979) and highest semantic AP (0.604). Relative to correspondence supervision alone, the full objective improves NYUv2 AP by 0.139 while further reducing correspondence error by 8.7\%. These results demonstrate that the two objectives are complementary: correspondence supervision improves cross-view localisation, while similarity regularisation helps retain pretrained semantic structure, enabling simultaneous improvements in both tasks.

\section{Statistical reliability and generalisation}
\label{app:robustness}

\subsection{Statistical reliability of downstream improvements}
\label{app:statistics}

To assess the reliability of our results, we repeat training of our typed multiview representation (MVT) across three independent seeds and report paired bootstrap confidence intervals for downstream performance. We examine whether the improvements in correspondence and semantic consistency persist across runs, and whether the learned geometric features preserve the downstream performance of pretrained DINOv3, avoiding the degradation observed with invariance-focused multiview models such as MVFM.

\begin{table*}[t]
    \centering
    \footnotesize
    \setlength{\tabcolsep}{5pt}
    \begin{tabular}{@{}lccc@{}}
        \toprule
        Benchmark / metric
        & Frozen DINOv3
        & Ours
        & $\Delta$ 95\% cluster CI \\
        \midrule
        NAVI Multiview correspondence error $\downarrow$
        & 0.0853 & \textbf{0.0707}
        & $[-0.0219,-0.0071]$ \\
        NYUv2 foreground AP $\uparrow$
        & 0.582 & \textbf{0.603}
        & $[+0.0149,+0.0279]$ \\
        NAVI normal consistency ($^\circ$) $\downarrow$
        & 18.79 & \textbf{18.12}
        & $[-1.09,-0.34]$ \\
        \midrule
        ABC tensor $\ell_2$ error $\downarrow$
        & 0.3227 & \textbf{0.3203}
        & $[-0.0077,+0.0028]$ \\
        ABC principal-axis error ($^\circ$) $\downarrow$
        & 27.32 & \textbf{26.89}
        & $[-1.02,+0.20]$ \\
        ScanNet++ tensor $\ell_2$ error $\downarrow$
        & 0.4707 & \textbf{0.4681}
        & $[-0.0038,-0.0014]$ \\
        ScanNet++ principal-axis error ($^\circ$) $\downarrow$
        & 48.03 & \textbf{47.23}
        & $[-1.56,-0.13]$ \\
        \bottomrule
    \end{tabular}
    \caption{\textbf{Reliability of downstream performance.}
    Correspondence, semantic, and normal results average three independently trained MVT seeds. ABC results average three MVT seeds and three probe seeds; ScanNet++ results average three probe seeds for one MVT checkpoint. We report paired cluster-bootstrap 95\% confidence intervals for $\Delta=\mathrm{Ours}-\mathrm{DINOv3}$, where negative differences favour ours for error metrics. Ours uses $A$ for correspondence and semantics, frozen DINOv3+$B^{(1)}$+$B^{(2)}$ for normals and ScanNet++ tensor error, and frozen DINOv3+$B^{(2)}$ for the remaining curvature metrics. ScanNet++ evaluates curved regions ($\alpha\geq0.20$) in 10 rooms excluded from representation and probe training, using curvature-balanced probe training.}
    \label{tab:app_seeds}
\end{table*}

\paragraph{Reliable multiview improvements.}
Across three training seeds, our invariant features reduce NAVI correspondence error by 17.1\% relative to frozen DINOv3 and improve NYUv2 foreground AP by 2.1 percentage points. The paired confidence intervals exclude zero for both metrics, supporting the improvements observed in the main paper. These results demonstrate that the invariant component of our typed representation provides the cross-view benefits targeted by existing multiview learning approaches.

\paragraph{Preserving geometric performance.}
Crucially, these multiview improvements are achieved without sacrificing the geometric utility of pretrained DINOv3 features. Augmenting frozen DINOv3 with our equivariant features matches or improves its performance across normal and principal curvature anisotropy tasks. NAVI normal consistency improves by 0.67$^\circ$, while ScanNet++ tensor and principal-axis errors also decrease, with paired confidence intervals excluding zero. On ABC, both metrics remain close to DINOv3, with intervals including zero. This is consistent with our central hypothesis: explicitly separating invariant and rotation-equivariant representations allows multiview consistency to improve while retaining the geometric information that invariance-focused approaches such as MVFM can suppress.

\paragraph{Statistical interpretation and generalisation.}
We compute confidence intervals by resampling independent evaluation groups, keeping observations from the same scene or object together and using identical resamples for both methods. This accounts for correlations between views and pixels, providing uncertainty estimates for the paired performance differences. These intervals reflect evaluation-set uncertainty, distinct from the variability assessed through independent training seeds. The ScanNet++ results additionally demonstrate geometric performance on 10 unseen real-world rooms, although they use a single MVT checkpoint. Together, the results show that the gains in multiview consistency are accompanied by the preservation of DINOv3-level geometric performance across synthetic and real-world evaluations.

\subsection{Applicability to other foundation models}
\label{app:other_backbones}

Our typed representation is not specific to DINOv3. To evaluate its applicability to other pretrained visual representations, we extend our framework to DINOv2 ViT-S/14 with registers, using the same invariant scalar ($A$), equivariant vector ($B^{(1)}$), and tensor ($B^{(2)}$) feature decomposition. We train separate rank-16 LoRA adapters for 12 epochs on ScanNet++, adapting the feature extraction and projection dimensions to the DINOv2 architecture. As in our main experiments, the resulting representations require only a single RGB image at inference time, without camera poses or depth.

\begin{table}[t]
    \centering
    \small
    \setlength{\tabcolsep}{14pt}
    \begin{tabular}{@{}lcc@{}}
        \toprule
        Metric & Frozen  & Typed  \\
        \midrule
        NAVI Wild correspondence error $\downarrow$
            & 0.1112 & \textbf{0.0968} \\
        NYUv2 foreground AP $\uparrow$
            & 0.562 & \textbf{0.604} \\
        NAVI normal MAE ($^\circ$) $\downarrow$
            & 16.60 & \textbf{16.42} \\
        ABC principal-axis error ($^\circ$) $\downarrow$
            & 26.90 & \textbf{26.42} \\
        ABC tensor error $\downarrow$
            & \textbf{0.317} & 0.318 \\
        \bottomrule
    \end{tabular}
    \caption{\textbf{Applicability to DINOv2 ViT-S/14 with registers.}
    Comparison between frozen pretrained DINOv2 features and their typed adaptation. Typed features use $A$ for correspondence and cross-view semantic segmentation, frozen DINOv2+$B^{(1)}$+$B^{(2)}$ for surface normal prediction, and frozen DINOv2+$B^{(2)}$ for principal curvature anisotropy prediction.}
    \label{tab:app_backbones}
\end{table}

\Cref{tab:app_backbones} shows that typed adaptation also improves correspondence and semantic retrieval on DINOv2, reducing NAVI Wild correspondence error by 13.0\% and increasing NYUv2 foreground AP by 4.2 percentage points. Geometric improvements are more modest, with slightly lower normal and principal-axis errors but essentially unchanged curvature tensor error. These results suggest that the benefits of typed representations extend beyond DINOv3, although their effectiveness varies across tasks.

\section{Additional implementation details}
\label{app:implementation}

Code and configuration files will be released for reproducibility.

\subsection{Backbone adaptation and typed projectors}
\label{subsec:backbone_adaptation_typed_projectors}

\paragraph{Backbone adaptation.}
We use a pretrained DINOv3 ViT-S/16 backbone with frozen weights and three independent sets of LoRA adapters, one for each feature type ($\ell=0,1,2$). Each adapter modifies the query and value projections of all transformer blocks, with rank $r=16$ and scaling $\alpha=32$. For each branch, we concatenate the 384-dimensional patch features from blocks $2,5,8,11$ (zero-indexed), yielding a 1536-dimensional representation.

\paragraph{Typed projectors.}
Each feature type is produced by a separate pointwise MLP projector. For the invariant branch, we combine an MLP operating on the concatenated patch features $Z_{i,0}$ with an identity-initialised residual projection of the 384-dimensional patch features $Z_{i,0}^{(11)}$ from the final transformer block:
\begin{equation}
    A_i=P_{\mathrm{skip}}(Z_{i,0}^{(11)})+P_0(Z_{i,0}).
    \label{eq:invariant_projector}
\end{equation}
For each geometric branch $\ell\in\{1,2\}$, an independent MLP followed by $2\ell+1$ linear heads produces the components of each irrep copy. The geometric projectors use bias-free linear layers, RMS normalisation, and GELU activations. All branches have disjoint trainable parameters, allowing the invariant and equivariant objectives to optimise independently.

\subsection{Degree-two rotation recovery and implicit differentiation}
\label{app:b2_implementation}

We provide additional details on the construction of the degree-two representation, rotation recovery, and gradient computation used to train tensor $B^{(2)}$ features in \cref{subsec:equivariance_loss}.

\paragraph{Degree-two rotation representation.}
We represent degree-two features using the five-dimensional space of symmetric traceless $3\times3$ tensors. Given an orthonormal basis $\{E_r\}_{r=1}^{5}$ of this space, a tensor $Q=\sum_r q_r E_r$ transforms under $R\in\SO(3)$ as $Q\mapsto RQR^\top$. The corresponding representation matrix is
\begin{equation}
    D^{(2)}(R)_{rs}
    =
    \operatorname{tr}(E_r^\top R E_s R^\top).
    \label{eq:app_d2_action}
\end{equation}
We obtain the basis from the symmetric Cartesian tensor representation implemented in \texttt{e3nn} \cite{geiger2022e3nn}.

\paragraph{Rotation optimisation.}
Given corresponding degree-two features
$\{(\mathbf x_k,\mathbf y_k)\}_{k=1}^{K}$,
normalised independently within each irrep copy, we form the uncentred cross-covariance
\begin{equation}
    C^{(2)}
    =
    \frac{1}{K}\sum_{k=1}^{K}
    \mathbf y_k\mathbf x_k^\top.
\end{equation}
We estimate the relative rotation by maximising
\begin{equation}
    R^\star
    \approx
    \arg\max_{R\in\SO(3)}
    \operatorname{tr}\left(
        C^{(2)\top}D^{(2)}(R)
    \right).
    \label{eq:app_b2_objective}
\end{equation}
Since $D^{(2)}(R)$ depends quadratically on $R$, this objective can be expressed as
$f(R)=\operatorname{vec}(R)^\top S\operatorname{vec}(R)$
for a symmetric matrix $S\in\mathbb R^{9\times9}$.

We approximately solve this optimisation using 512 Super-Fibonacci sampled rotations \cite{alexa2022super}, followed by six Newton-style refinement steps on $\SO(3)$. Each step uses a regularised tangent-space Hessian and a rotation update parametrised by the exponential map. The search and refinement are performed without gradient tracking.

\paragraph{Implicit differentiation.}
To propagate gradients through the recovered rotation, we use a local implicit-differentiation approximation rather than differentiating through the numerical solver.

Let $R^\star$ denote the refined rotation, and define
\begin{equation}
    h(\boldsymbol\omega;S)
    =
    f\left(
        \exp\left(\sum_a\omega_aG_a\right)R^\star
    \right),
\end{equation}
where $G_a$ are the generators of $\mathfrak{so}(3)$. At a stationary local maximum, implicit differentiation of
$\nabla_{\boldsymbol\omega}h(\mathbf0;S)=\mathbf0$
gives
\begin{equation}
    \mathrm d\boldsymbol\omega
    =
    -H^{-1}
    \mathrm d_S\left(
        \nabla_{\boldsymbol\omega}h
    \right),
    \label{eq:app_b2_implicit}
\end{equation}
where $H$ is the tangent-space Hessian and $\mathrm d_S$ denotes the differential with respect to $S$ at fixed tangent coordinates and base rotation.

In practice, we construct a differentiable surrogate that preserves the recovered rotation while approximating its gradient without backpropagating through the numerical solver. We recompute the tangent-space gradient $\mathbf g$ at $R^\star$ and form a detached, regularised inverse negative Hessian $M\approx(-H)^{-1}$. Using the stop-gradient operator $\operatorname{sg}$, we define
\begin{equation}
\begin{aligned}
    \widetilde{\boldsymbol\omega}
    &=M\left(\mathbf g-\operatorname{sg}(\mathbf g)\right),\\
    \hat R
    &=\exp\left(
        \sum_a\widetilde\omega_aG_a
    \right)\operatorname{sg}(R^\star).
\end{aligned}
\label{eq:app_b2_surrogate}
\end{equation}
In the forward pass, $\widetilde{\boldsymbol\omega}=\mathbf0$, so $\hat R=R^\star$. During backpropagation, the stop-gradient term vanishes from the derivative, yielding $\mathrm d\widetilde{\boldsymbol\omega}=M\,\mathrm d\mathbf g$. This approximates the implicit gradient of a stationary rotation optimum rather than the exact derivative of the finite-step solver. Further implementation details will be provided in the released code.

\subsection{Mathematical formulations of geometric regularisers}
\label{app:geometry_regularisation}

We provide the mathematical definitions of the four geometric feature regularisers introduced in \cref{subsec:geometry_regularisation}. Each regulariser operates independently on the full dense feature maps of both views, for each degree $\ell\in\{1,2\}$. Unlike the correspondence-based rotation objectives, these regularisers do not use sparse tracks, camera poses, or depth-validity masks.

Let $u_{v,k}(q)\in\mathbb R^{d_\ell}$ denote the normalised feature of copy $k$ at spatial location $q$ in view $v\in\{i,j\}$, where $d_\ell=2\ell+1$ and $S=HW$ is the number of feature map locations. We omit the degree superscript on $u$ for clarity.

\paragraph{Inter-copy decorrelation.}
To discourage redundancy between feature copies, we penalise their spatially averaged inner products. Defining
\begin{equation}
    G_{v,km}
    =
    \frac{1}{S}
    \sum_q u_{v,k}(q)^\top u_{v,m}(q),
\end{equation}
the decorrelation regulariser is
\begin{equation}
    \mathcal R_{\mathrm{decorr}}^{(\ell)}
    =
    \frac{1}{2m_\ell(m_\ell-1)}
    \sum_{v\in\{i,j\}}
    \sum_{k\neq m}G_{v,km}^2.
    \label{eq:geometry_decorr}
\end{equation}
Spatial averaging encourages feature copies to differ across the image without imposing pointwise orthogonality.

\paragraph{Spatial directional isotropy.}
For each feature copy, we compute the uncentred spatial second-moment matrix
\begin{equation}
    C_{v,k}
    =
    \frac{1}{S}\sum_q u_{v,k}(q)u_{v,k}(q)^\top.
\end{equation}
We encourage directional variation across all dimensions of the irrep by penalising deviations from an isotropic second moment:
\begin{equation}
    \mathcal R_{\mathrm{spcov}}^{(\ell)}
    =
    \frac{1}{2m_\ell}
    \sum_{v\in\{i,j\}}\sum_{k=1}^{m_\ell}
    \left\|
        C_{v,k}-\frac{I_{d_\ell}}{d_\ell}
    \right\|_F^2,
    \label{eq:geometry_spcov}
\end{equation}
where $I_{d_\ell}$ is the $d_\ell\times d_\ell$ identity matrix.

\paragraph{Spatial zero-mean regularisation.}
To suppress persistent directional offsets across the image, we penalise the spatial mean of each feature copy:
\begin{equation}
    \mathcal R_{\mathrm{mean}}^{(\ell)}
    =
    \frac{1}{2m_\ell}
    \sum_{v\in\{i,j\}}\sum_{k=1}^{m_\ell}
    \left\|
        \frac{1}{S}\sum_q u_{v,k}(q)
    \right\|_2^2.
    \label{eq:geometry_mean}
\end{equation}

\paragraph{Edge-aware spatial smoothness.}
We encourage neighbouring geometric features to be similar while allowing larger differences across image boundaries. 
We therefore weight each neighbouring feature difference according to the corresponding RGB difference.
Let $I_v^\downarrow$ denote the RGB image average-pooled to the feature-map resolution. For neighbouring grid locations $q,q'$, we define the edge-aware weight
\begin{equation}
    w_v(q,q')
    =
    \exp\left(
        -\frac{
            \|I_v^\downarrow(q)-I_v^\downarrow(q')\|_1
        }{3\sigma}
    \right),
    \label{eq:geometry_edge_weight}
\end{equation}
where $\sigma$ controls sensitivity to RGB differences. Neighbours with similar colours receive weights close to one, while stronger colour differences are assigned smaller weights.

Let $\mathcal E_x$ and $\mathcal E_y$ denote the sets of horizontally and vertically adjacent grid-location pairs. For each direction $a\in\{x,y\}$, we compute the mean weighted squared feature difference:
\begin{equation}
    \mathcal S_{v,k}^{a}
    =
    \frac{1}{|\mathcal E_a|}
    \sum_{(q,q')\in\mathcal E_a}
    w_v(q,q')
    \|u_{v,k}(q)-u_{v,k}(q')\|_2^2.
\end{equation}
The smoothness regulariser averages these differences over both directions, views and feature copies:
\begin{equation}
    \mathcal R_{\mathrm{smooth}}^{(\ell)}
    =
    \frac{1}{4m_\ell}
    \sum_{v\in\{i,j\}}\sum_{k=1}^{m_\ell}
    \left(\mathcal S_{v,k}^{x}
    +\mathcal S_{v,k}^{y}\right).
    \label{eq:geometry_smoothness}
\end{equation}

\paragraph{Compatibility with rotation equivariance.}
All four regularisers are invariant under applying the same orthogonal representation matrix $D^{(\ell)}(R)$ to every feature copy within a view, while holding spatial locations and RGB edge weights fixed. The inter-copy inner products and squared feature differences are preserved by orthogonal transformations, while the spatial second moments and means transform covariantly. Consequently, the regularisers do not impose a preferred orientation in the irrep space and are compatible with the prescribed $\SO(3)$ transformation laws. They can therefore be combined with the equivariance objective as described in \cref{eq:geometry_total}.

\subsection{Training configuration and parameter counts}
\label{app:training_configuration}

We train on ScanNet++ DSLR image pairs using a frozen DINOv3 ViT-S/16 backbone with separate LoRA adapters for $A$, $B^{(1)}$, and $B^{(2)}$. Each branch extracts features from transformer blocks $2,5,8,11$ (zero-indexed) and applies an independent MLP projector with hidden width $768$. The output multiplicities are $(m_0,m_1,m_2)=(384,384,384)$, yielding $384$, $1{,}152$, and $1{,}920$ channels, respectively. LoRA is applied to the query and value projections of all attention blocks with rank $16$ and $\alpha=32$.

Training uses $219$ ScanNet++ scenes, with $10$ scenes reserved for validation. We sample $220$ image pairs per training scene per epoch, requiring a stored pair-overlap score of at least $0.35$ and $128$ depth-consistent correspondences per accepted pair. Both views undergo independent random $90^\circ$ rotations with corresponding camera-frame adjustments. Images are processed at $512\times512$ resolution, producing $32\times32$ feature maps.

We optimise all branches jointly using AdamW for $12$ epochs, with batch size $16$, learning rate $3\times10^{-4}$, weight decay $10^{-4}$, and a one-epoch linear warm-up followed by cosine decay to $1.5\times10^{-5}$. The three branch objectives have equal outer weights; their component coefficients are given in \cref{tab:app_loss_weights}. Validation is performed after each epoch. 

The separate-LoRA model has $8.41$M trainable parameters, compared with $7.82$M for the shared-LoRA variant, excluding the frozen backbone and downstream probes.

\begin{table}[t]
    \centering
    \footnotesize
    \setlength{\tabcolsep}{6pt}
    \begin{tabular}{@{}lc@{}}
        \toprule
        Objective component & Weight \\
        \midrule
        $A$: dense softargmax localisation & $1.00$ \\
        $A$: teacher similarity preservation & $0.75$ \\
        Each $B$: rotation-recovery loss & $1.00$ \\
        Each $B$: GT-rotation feature residual & $1.00$ \\
        Each $B$: cross-copy decorrelation & $0.25$ \\
        Each $B$: spatial directional isotropy & $0.15$ \\
        Each $B$: spatial mean penalty & $0.05$ \\
        Each $B$: edge-aware smoothness & $0.05$ \\
        \bottomrule
    \end{tabular}
    \caption{\textbf{Representation-training loss weights.}
    The two geometric branches use the same coefficients, applied to their own features. Within-view objectives and dense regularisers are averaged over the two views before weighting.}
    \label{tab:app_loss_weights}
\end{table}

\begin{table}[t]
    \centering
    \footnotesize
    \setlength{\tabcolsep}{4pt}
    \begin{tabular}{@{}lr@{}}
        \toprule
        Trainable module & Parameters \\
        \midrule
        $A$ LoRA & 294,912 \\
        $B^{(1)}$ LoRA & 294,912 \\
        $B^{(2)}$ LoRA & 294,912 \\
        $A$ projector & 1,624,320 \\
        $B^{(1)}$ projector & 2,655,744 \\
        $B^{(2)}$ projector & 3,245,568 \\
        \midrule
        Total projectors & 7,525,632 \\
        \midrule
        Total LoRA (separate) & 884,736 \\
        \textbf{Total (separate LoRA)} & \textbf{8,410,368} \\
                
        \midrule
        Total LoRA (shared) & 294,912 \\
        \textbf{Total (shared LoRA)} & \textbf{7,820,544} \\
        \bottomrule
    \end{tabular}
    \caption{\textbf{Trainable parameters.}
    Counts exclude the frozen DINOv3 backbone, frozen similarity teacher, and downstream probes. The separate-LoRA model uses three independent rank-16 Q/V adapter sets, whereas the shared-LoRA variant uses one adapter set with the same three projector branches. Both variants have 7,525,632 trainable projector parameters.}
    \label{tab:app_params}
\end{table}

\section{Additional evaluation details}
\label{app:evaluation_details}

All downstream tasks evaluate frozen representations. Point correspondence and cross-view semantic retrieval compare descriptors without fitting task-specific heads, while surface normals and curvature anisotropy use independently trained probes. Within each benchmark, methods follow the same evaluation protocol, although their feature extraction and multiview context may differ. Our typed representations process images independently, whereas MVFM may jointly process multiple images. Pose-free MVFM uses image context without camera poses; posed MVFM variants additionally receive Pl\"ucker-ray inputs constructed from camera calibration or, where required, the evaluator's synthetic camera convention.

\subsection{Cross-view point correspondence}
\label{app:eval_correspondence}

We evaluate point correspondence on the NAVI Multiview and Wild partitions, as described in \cref{sec:cross_view_point_correspondence}. For predicted target locations $\hat{\mathbf p}_{j,q}$ and ground-truth locations $\mathbf p^{\mathrm{gt}}_{j,q}$, we report the mean longer-edge-normalised localisation error:
\begin{equation}
  E_{\mathrm{loc}}=\frac{1}{N}\sum_{q=1}^{N}
  \frac{\|\hat{\mathbf p}_{j,q}-\mathbf p^{\mathrm{gt}}_{j,q}\|_2}{\max(H,W)},
  \label{eq:app_loc_error}
\end{equation}
where $H,W$ denote the processed target image dimensions. We additionally report results for wide-baseline pairs with relative camera rotation of at least $30^\circ$. The evaluation comprises 1,025 Multiview and 992 Wild correspondences, including 853 and 848 wide-baseline correspondences, respectively.

\subsection{Cross-view semantic segmentation}
\label{app:eval_semantics}

We provide additional details of the training-free retrieval evaluation in \cref{sec:cross_view_semantic_segmentation}.

\paragraph{Query selection.}
For NYUv2, labelled test images are grouped by room into sets of two to four views. We sample one source point per eligible semantic class and view, requiring sufficient class coverage in both source and target images. The foreground setting excludes structural and catch-all classes from query selection but retains them as target negatives, while the All-40 setting permits all NYU40 classes. Unlabelled pixels are ignored.

For NAVI, we construct two- to four-view sets from the Multiview and Wild collections. Queries are sampled from depth-positive object regions, with zero-depth pixels defining the background. This evaluates cross-view foreground retrieval rather than multiclass semantic labelling.

\paragraph{Scoring.}

Feature maps are bilinearly resized to $120\times160$ on NYUv2 and $128\times128$ on NAVI, then $\ell_2$-normalised per spatial location. Each source descriptor is compared by cosine similarity against valid pixels in the remaining views, with scores pooled across views. Positives are pixels of the queried semantic class (NYUv2) or object foreground (NAVI).

We report average precision averaged over point queries, without fitting a classifier or segmentation head. This measures \emph{cross-view point-query retrieval}, rather than conventional multiclass segmentation mIoU.

\subsection{Surface normal estimation}
\label{app:eval_normals}

We provide additional details of the NAVI normal-probe evaluation described in \cref{sec:surface_normal_estimation}.

\paragraph{Data and supervision.}
Ground-truth camera-space normals are computed from depth using local 3D surface geometry and oriented towards the camera. Invalid depths and discontinuities are excluded. Depth-guided foreground cropping is applied consistently across methods, although depth is not provided as input to the probe.

\paragraph{Probe training.}
For each frozen representation, we train an independent DPT-style convolutional probe with 256 hidden channels. Training minimises masked squared error between normalised predictions and targets, using AdamW with weight decay $10^{-4}$ and a two-epoch linear warm-up followed by cosine learning-rate decay. Our DINOv3-based representations process images independently, whereas pose-free MVFM may use four-view context.

\paragraph{Cross-view consistency and camera-roll robustness.}
Cross-view consistency is measured using depth- and pose-consistent correspondences between calibrated NAVI image pairs. Predicted normals are transformed into a common camera frame using the ground-truth relative rotation, and their angular disagreement is averaged over valid correspondences. We additionally evaluate wide-baseline pairs with relative camera rotations of at least $25^\circ$. This measures prediction consistency rather than equivariance of the underlying learned features.

To assess out-of-distribution camera-roll robustness, we evaluate the trained probes on images rotated in-plane by $0^\circ$, $45^\circ$, $90^\circ$, $135^\circ$ and $180^\circ$, with corresponding transformations of the ground-truth camera-space normals. The representation and probe remain frozen, and we report the $180^\circ$ result as the OOD camera-roll metric. While multiples of $90^\circ$ are included as augmentation during representation training, the downstream probes are trained without in-plane rotation augmentation.

\subsection{Principal curvature anisotropy}
\label{app:eval_curvature}

We provide additional details for the ABC curvature anisotropy experiment in \cref{sec:principal_curvature}. The benchmark comprises 64 training, 16 validation, and 16 test CAD objects, with six rendered views per object and disjoint object splits. Meshes are centred and normalised before rendering. Ground-truth principal curvatures and directions are derived from mesh-corner shape operators, interpolated at visible surface points, and transformed into camera coordinates.

\paragraph{Anisotropy representation.}

Let $\kappa_1\geq\kappa_2$ denote the signed principal curvatures, with corresponding orthonormal directions $\mathbf d_1,\mathbf d_2$. We define the normalised anisotropy magnitude as
\begin{equation}
  \alpha=\frac{\kappa_1-\kappa_2}
  {|\kappa_1|+|\kappa_2|+\kappa_0},
  \qquad \kappa_0=0.2.
  \label{eq:app_alpha}
\end{equation}
To capture directional anisotropy, we construct the symmetric traceless tensor
\begin{equation}
  Q=\frac{\alpha}{\sqrt{2}}
  (\mathbf d_1\mathbf d_1^\top-\mathbf d_2\mathbf d_2^\top),
  \label{eq:app_curvature_tensor}
\end{equation}
represented in an orthonormal five-dimensional degree-two basis, such that $\|Q\|_F=\alpha$. This formulation captures both anisotropy magnitude and principal orientation without requiring regression of signed curvature magnitudes.

\paragraph{Probing protocol.}
We freeze each representation and train separate pointwise $1\times1$ and spatial DPT probes to predict five tensor coefficients and a scalar anisotropy magnitude. The pointwise probe uses GroupNorm, while DPT uses a hidden width of 192. All probes are trained using AdamW with a masked objective combining tensor prediction, anisotropy magnitude, and tensor-norm consistency losses. We select checkpoints by validation mean tensor error. Geometric feature copies are independently unit-normalised and, when concatenated with backbone features, scaled by $0.25$. Full optimisation settings and loss definitions will be provided in the released code.

\paragraph{Evaluation.}
We report mean tensor error $\|\hat Q-Q\|_F$, anisotropy magnitude MAE and Pearson correlation, and principal-axis angular error
\begin{equation}
  \theta_{\mathrm{axis}}=
  \arccos\!\left(
  |\hat{\mathbf d}_1^\top\mathbf d_1|
  \right),
  \label{eq:app_axis_error}
\end{equation}
evaluated on valid pixels with ground-truth $\alpha\geq0.2$. The absolute value accounts for the sign ambiguity of principal directions. To test robustness to camera orientation beyond the training viewpoints, we additionally evaluate the same frozen representations and trained probes on newly rendered test-object views with camera rolls of $0^\circ$, $45^\circ$, $90^\circ$, $135^\circ$, and $180^\circ$, without further optimisation.

\end{document}